\documentclass{article}
\PassOptionsToPackage{numbers,sort&compress}{natbib}
\usepackage[hybrid,english]{ktreport}
\setcitestyle{numbers,square,comma,sort&compress}
\usepackage{xspace,booktabs,graphicx,enumitem,amsmath,xcolor}
\usepackage{tabularx,multirow,array,adjustbox,float,placeins,wrapfig}

\title{Mi:dm K 3.0 Pro}
\subtitle{From Intelligence to Action — Efficient AI for Korean Enterprises}
\author{AX Future Technology Institute, Korea Telecom}
\begin{document}
\maketitle

\begin{abstract}
KT develops Mi:dm K 3.0 Pro as a foundation model for solving complex problems and carrying out practical tasks in Korean. Building on Mi:dm K 2.5 Pro, released in March 2026, we revise the model architecture, training data, training methods, and inference stack. We focus on domain-specific knowledge in Korean, reasoning on difficult problems, long-context understanding, and agentic capabilities. With a context window of up to 256K tokens and access to a range of tools, the model substantially improves on its predecessor in tasks such as document analysis, document generation, and software development. A hybrid mixture of experts (MoE) architecture, adjustable reasoning effort, and serving optimizations help control operating costs while maintaining high performance. We also emphasize safety and reliability for enterprise use. Our goal is to help customers complete tasks that extend beyond question answering, improve productivity, and create new business value. Mi:dm K 3.0 Pro is available via API through \href{https://tokenfactory.kt.com/}{KT Token Factory} and \href{https://openrouter.ai/kt/midm-k-3.0-pro}{OpenRouter}.
\end{abstract}

\section{Introduction}

We designate Mi:dm K 3.0 Pro around three priorities: \textbf{work capability}, \textbf{usability in Korean}, and \textbf{reasoning efficiency}. The model should be able to reason through complex problems posed in Korean and use tools across different environments to complete tasks within a given time and compute budget.

Relative to Mi:dm K 2.5 Pro~\cite{kt2026midmk25}, we improve the architecture, extend the context window, and make reasoning more efficient. We also strengthen the model's ability to act as an agent and handle everyday tasks. The mixture of experts (MoE) architecture increases model capacity while limiting the number of parameters active at inference time. This improves generation efficiency and lowers serving costs, particularly for on-premises deployments with limited GPU resources. The extended context window of up to 256K tokens supports long-document analysis and complex workflows.

We focus on work that takes place in environments such as terminals and document editors. Mi:dm K 3.0 Pro can sustain multistep tasks over longer periods, use tools, and combine several operations to complete a task. These improvements translate into substantial gains over the previous generation on benchmarks of agentic capabilities and workplace tasks. In mathematics and other STEM fields, we expand the model's knowledge and strengthen its ability to reason with that knowledge. Improvements in Korean and English instruction following also make the model more useful in conversation and in agent environments that require precise execution of complex instructions.

Mi:dm K 3.0 Pro supports several reasoning modes, including a low reasoning effort mode that reduces computational cost. Users can choose the level of reasoning effort to suit the difficulty of a task and their latency requirements, trading off response quality against inference cost.

To shorten development cycles for future models, we aim to automate evaluation, data construction, and training and to reuse records from earlier experiments.

\section{Model}

\subsection{Architecture}

We initialize Mi:dm K 3.0 Pro from the pre-trained weights of Nemotron 3 Super~\cite{nvidia2026nemotron3super} and perform continued pre-training (CPT). We retain the hybrid architecture of the base model, which combines Mamba-2 blocks~\cite{pmlr-v235-dao24a}, attention blocks with grouped-query attention (GQA)~\cite{ainslie-etal-2023-gqa}, and LatentMoE layers~\cite{pmlr-v306-elango26a}. To tokenize Korean more efficiently, we extend the tokenizer vocabulary and expand the vocabulary dimension of both the input embedding matrix and the language modeling head (LM head).

\subsection{Vocabulary Extension}
\label{sec:vocabulary_extension}

We add 20,480 Korean byte-pair encoding (BPE) tokens to the original 131,072 tokens in Nemotron 3 Super, bringing the vocabulary size to 151,552. We preserve the original token IDs and the corresponding rows of the input embedding and LM head weight matrices. The Self-Tokenization Test~\cite{purason-etal-2026-teaching} confirms that the extended BPE merge rules can produce every new token.

After vocabulary extension, the tokenizer can encode the same Korean text with new tokens. The initialization of the corresponding weights therefore affects performance before CPT begins. To isolate this effect, we hold the corpus-derived vocabulary extension fixed and vary only the initialization method on Nemotron 3 Nano 30B-A3B~\cite{nvidia2025nemotron3nanoopen}. Fast Vocabulary Transfer (FVT) decomposes each new token into existing tokens and averages their embeddings~\cite{gee-etal-2022-fast}. Orthogonal Matching Pursuit (OMP) uses token representations learned by a reference model to initialize the new weights~\cite{goddard2025tokenizertransplantation}. We report differences in accuracy in percentage points (pp). We apply OMP to the 14,122 tokens with matching reference embeddings and FVT to the remaining 6,358. 
Compared with FVT alone, combining OMP and FVT improves accuracy on HAE-RAE, KMMLU, and CLIcK before preliminary CPT.

\begin{wraptable}{r}{0.49\columnwidth}
    \centering
    \caption{Vocabulary extensions. Token count reductions are relative to the original tokenizer on the Korean subset of FineWeb2. Accuracy (\%) is measured on Nemotron 3 Nano 30B-A3B before CPT.}
    \label{tab:vocab_selection}
    \scriptsize
    \setlength{\tabcolsep}{3pt}
    \resizebox{\linewidth}{!}{%
        \begin{tabular}{@{}lcc@{}}
            \toprule
            Metric & \shortstack{Corpus\\OMP + FVT} & \shortstack{Reference\\OMP} \\
            \midrule
            Token count reduction & 21.1\% & 18.3\% \\
            Tokens initialized by OMP & 14,122 & 20,480 \\
            \midrule
            HAE-RAE & 44.82 & 41.06 \\
            KMMLU & 36.62 & 41.62 \\
            CLIcK & 39.50 & 39.25 \\
            Mean (3 Korean benchmarks) & 40.31 & 40.64 \\
            \midrule
            MMLU & 71.19 & 71.21 \\
            \bottomrule
        \end{tabular}%
    }
\end{wraptable}

We also select tokens from the merge rules of an internal reference tokenizer so that every new token has a reference embedding. For comparison, we use the corpus-derived candidate that reduces token counts the most at the same vocabulary size. {Encoding the same text from the Korean FineWeb2 evaluation set~\cite{penedo2025fineweb2pipelinescale} with the reference-based extended tokenizer requires 18.3\% fewer tokens than with the original tokenizer.} The corpus-derived candidate reduces the token count by 21.1\% under the same conditions. The two configurations have similar mean accuracy on Korean benchmarks before CPT. Both also score close to the 71.07\% MMLU accuracy of Nemotron 3 Nano 30B-A3B without vocabulary extension (Table~\ref{tab:vocab_selection}).

We choose the reference-based extension for Mi:dm K 3.0 Pro. It allows us to initialize every new token from a reference embedding. Token counts change by at most 0.1\% each for English, code, Japanese, Chinese, and mathematics.

\begin{figure}[H]
    \centering
    \includegraphics[width=\columnwidth]{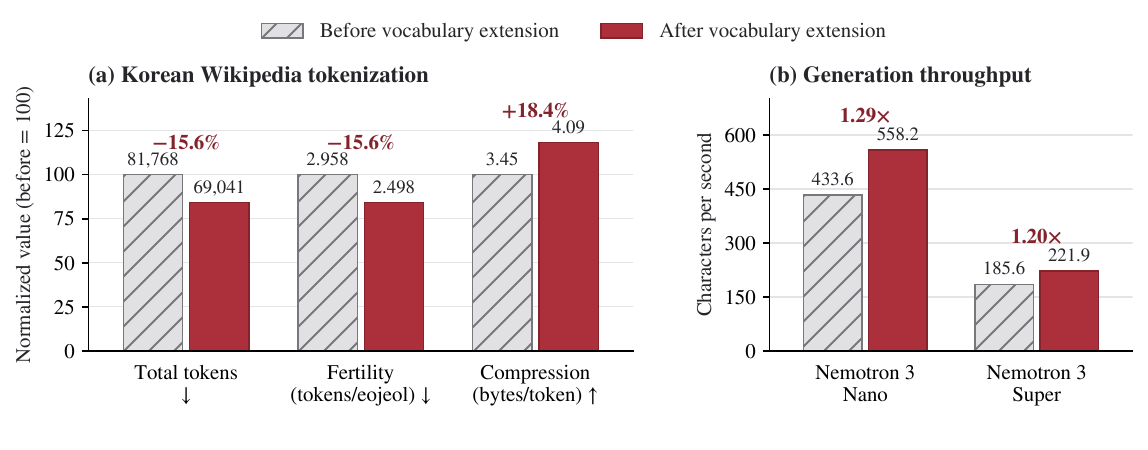}
    \caption{Korean tokenization efficiency and generation throughput before and after vocabulary extension. (a) Tokenization metrics on 100 Korean Wikipedia articles. Each metric is normalized to 100 before extension, with raw values above the bars. (b) Character throughput on Nemotron 3 Nano 30B-A3B and Nemotron 3 Super. We use vLLM~\cite{kwon2023efficient} on an H200 with a batch size of 1 and greedy decoding. Gray hatched bars show the original vocabulary and red bars the extended vocabulary.}
    \label{fig:tokenizer_efficiency_comparison}
\end{figure}

On a separate set of 100 Korean Wikipedia articles, the total token count falls from 81,768 to 69,041, a reduction of 15.6\% (Figure~\ref{fig:tokenizer_efficiency_comparison}a). Measured in characters per second, generation throughput rises to $1.29\times$ the original rate for Nemotron 3 Nano 30B-A3B and $1.20\times$ for Nemotron 3 Super (Figure~\ref{fig:tokenizer_efficiency_comparison}b). In tokens per second, throughput rises to approximately $1.06\times$ the original rate for both models.

\section{Continued Pre-Training and Long-Context Adaptation}
\label{sec:mid_training_long_context}

We run two rounds of CPT starting from Nemotron 3 Super~\cite{nvidia2026nemotron3super} to improve Korean comprehension and the use of domain-specific knowledge in Mi:dm K 3.0 Pro. The first round focuses on adaptation to Korean. The second targets domain-specific knowledge in Korean and problem solving in science and mathematics. We then increase the training sequence length from 8K to 512K for long-context adaptation.

\subsection{Comparing Training Configurations for Korean Adaptation}

We conduct preliminary experiments on Nemotron 3 Nano 30B-A3B, a smaller model in the same family, to select training configurations for Nemotron 3 Super. Following earlier work on language adaptation~\cite{fujita2026nemotronjapanese,swallow2026qwen3swallow}, we mix Korean and English data in a 1:1 ratio and hold the learning rate at $10^{-5}$. Early in training, KMMLU~\cite{son-etal-2025-kmmlu} rises from 48.14 to 56.69 and CLIcK~\cite{kim-etal-2024-click} from 37.94 to 64.16 (Figure~\ref{fig:cpt_design_evidence}a). Both scores continue to rise, although gains on KMMLU taper off.

\begin{figure}[!htbp]
    \centering
    \includegraphics[width=0.56\linewidth]{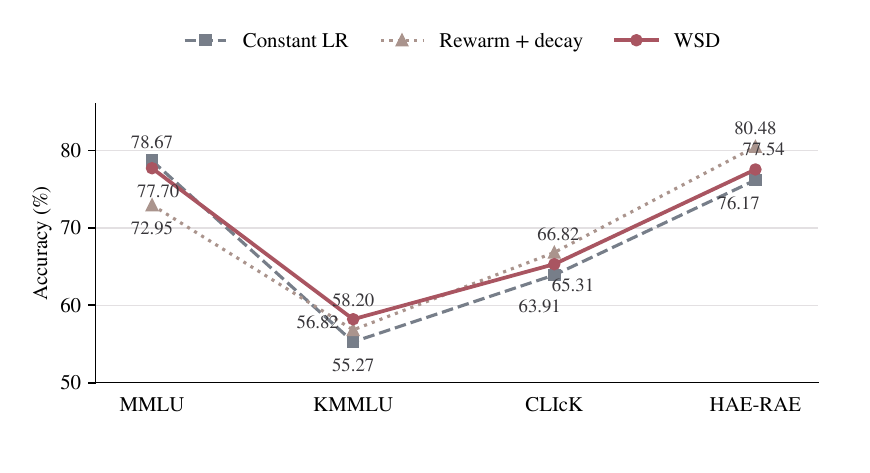}
    \caption{Benchmark scores for Nemotron 3 Nano 30B-A3B under different learning rate schedules at the same training step.}
    \label{fig:nano_lr_accuracy_lines}
\end{figure}

To examine how the learning rate affects Korean benchmarks and MMLU~\cite{hendryckstest2021}, we hold the data mixture fixed and compare three schedules: a constant learning rate, rewarming followed by decay, and warmup--stable--decay (WSD)~\cite{ibrahim2024simple,gupta2023continual}. WSD increases the learning rate, holds it constant, and then reduces it. WSD outperforms the constant schedule on KMMLU, CLIcK, and HAE-RAE~\cite{son-etal-2024-hae} (Figure~\ref{fig:nano_lr_accuracy_lines}). KMMLU reaches 58.20 under WSD compared with 55.27 under the constant schedule. MMLU scores differ by approximately 1~pp. We therefore adopt WSD for mid-training on Nemotron 3 Super.

In subsequent experiments, we combine WSD with the Korean vocabulary extension described in Section~\ref{sec:vocabulary_extension}. We select Korean data for quality and diversity and use RegMix~\cite{liu2025regmix} to determine the mixture proportions. After mid-training at 8K, we extend training sequences to 512K using long-context data from ProLong, NExtLong, and K2-V2~\cite{gao-etal-2025-train,pmlr-v267-gao25n,k2team2025k2v2}. Together, these changes yield higher Korean benchmark scores than the initial constant learning rate experiment.

\subsection{Learning Korean and Domain-Specific Knowledge in Mi:dm K 3.0 Pro}

\begin{figure*}[!t]
    \centering
    \includegraphics[width=\textwidth]{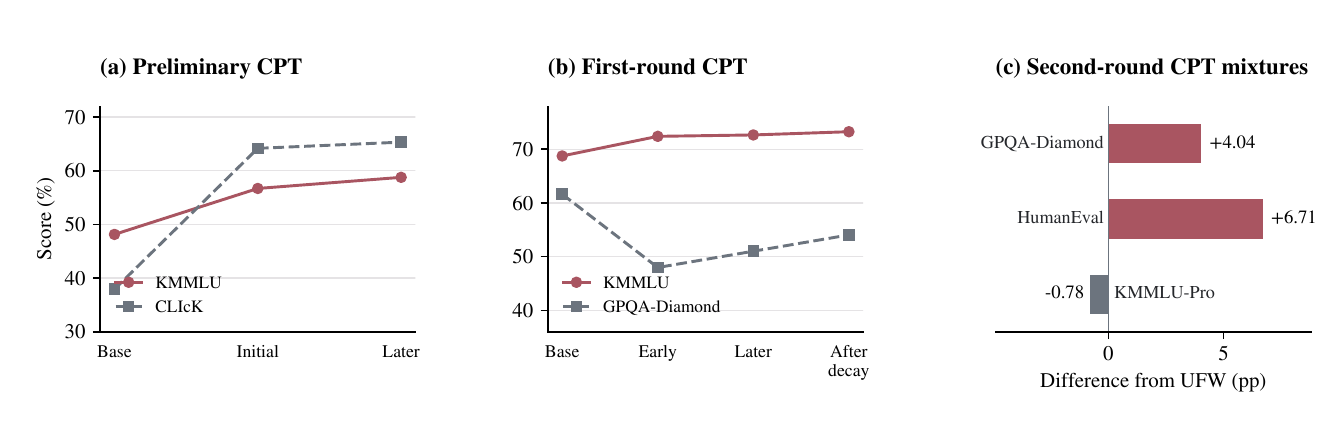}
    \caption{Training configurations and data mixtures for CPT. (a) Constant learning rate experiment on Nemotron 3 Nano 30B-A3B. (b) Mid-training in the first round of CPT on Nemotron 3 Super. (c) Preliminary comparison of data mixtures for the decay phase of the second round. Each bar shows the score with problem-solving data minus the score with UFW alone.}
    \label{fig:cpt_design_evidence}
\end{figure*}

\paragraph{Korean adaptation in the first round of CPT}
Based on the Nemotron 3 Nano 30B-A3B experiments, we use an 8K sequence length and WSD for the first round of CPT. We select Korean data for quality and diversity, use RegMix to combine the selected sources, and train on the resulting mixture alongside English data. Figure~\ref{fig:cpt_design_evidence}b tracks KMMLU during the first round of mid-training.

\begin{figure}[!htbp]
\centering
\includegraphics[width=0.8\linewidth]{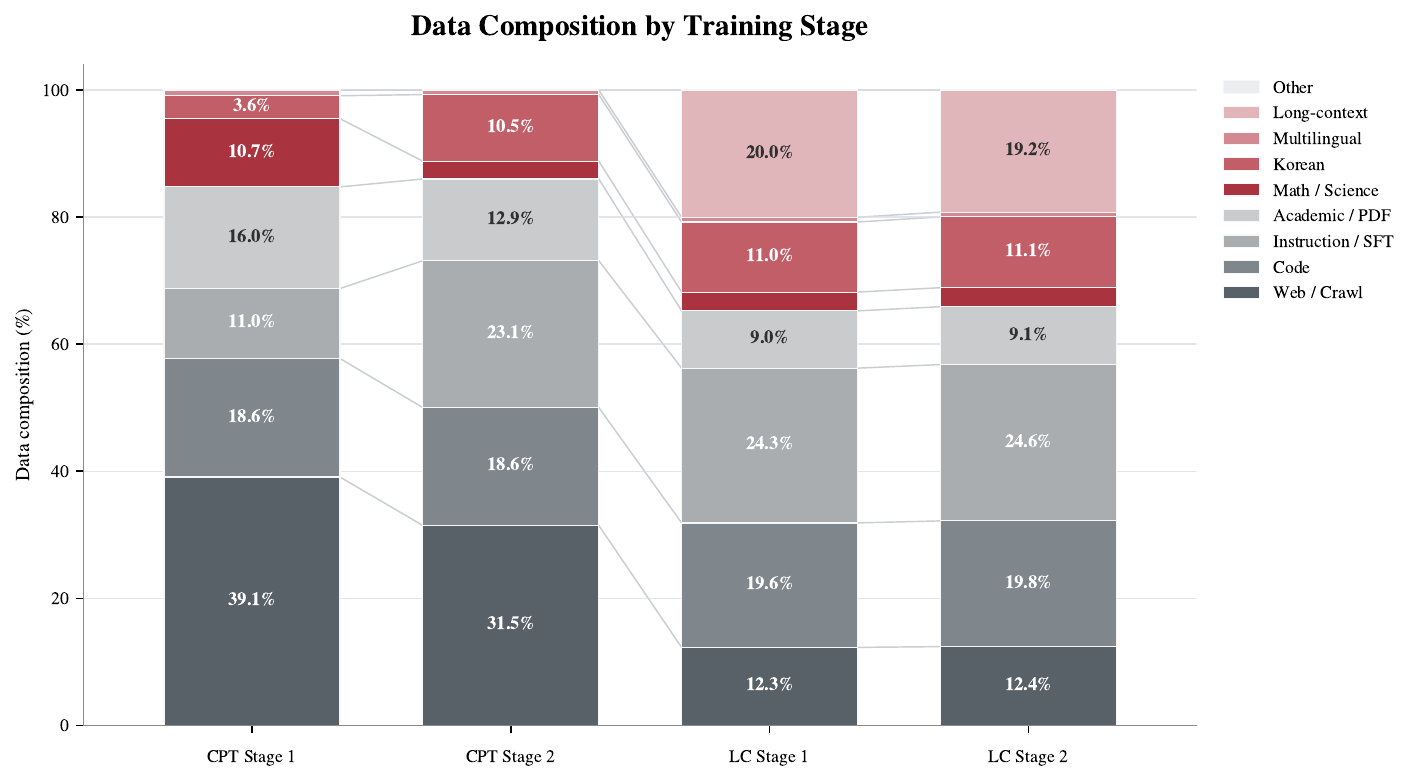}
\caption{Data composition across the CPT and long-context (LC) adaptation stages.}
\label{fig:cpt_lc_stage_curriculum}
\end{figure}

\paragraph{Domain knowledge and reasoning in the second round of CPT}
We begin the second round from an intermediate checkpoint of the first round (Mid Stage 1-2). Based on the Nemotron 3 Nano 30B-A3B results, we select science and mathematics data and mix them from the outset with general-purpose data that include Korean documents. We add more Korean documents during training.

To choose the data for learning rate decay, we compare two mixtures starting from a separate checkpoint, using the same training budget and learning rate. Adding biology, chemistry, and mathematics problem-solving examples to English data selected using Ultra-FineWeb (UFW)~\cite{wang2025ultrafineweb} improves GPQA-Diamond~\cite{rein2023gpqa} by 4.04~pp and HumanEval~\cite{chen2021humaneval} by 6.71~pp over UFW alone (Figure~\ref{fig:cpt_design_evidence}c).

During the decay phase, we combine science and mathematics problems with synthetic data targeting domain-specific knowledge in Korean and understanding of Korean language and culture. From the start to the end of this phase, KMMLU-Pro~\cite{hong2025kmmlupro} rises from 65.24 to 67.93, GPQA-Diamond from 59.09 to 62.12, and MATH-500 from 83.60 to 88.32 (Table~\ref{tab:cpt_final_results}).

\subsection{Long-Context Adaptation}

Starting from the checkpoint at the end of learning rate decay in the second round, we increase the training sequence length from 8K to 512K. We compare short-to-long sequence ratios of 8:2 and 6:4. The two mixtures perform similarly on RULER at lengths up to 256K, but the 8:2 mixture scores higher on GPQA-Diamond and HumanEval. We therefore begin long-context adaptation with an 8:2 ratio.

We start with long web documents based on NExtLong~\cite{pmlr-v267-gao25n}, then add long-context question answering data based on K2 Horizon~\cite{ifm2026k2horizon}. We increase the proportion of long sequences in the final phase. After adaptation, the mean RULER score across lengths from 4K to 256K is 90.38 (Table~\ref{tab:cpt_final_results}).

Figure~\ref{fig:cpt_lc_stage_curriculum} summarizes the stage-wise data mixtures. The proportion of web and crawl data decreases from 39.1\% in CPT Stage 1 to about 12\% in long-context adaptation, where long-context data account for approximately one-fifth of the mixture.

\subsection{Continued Pre-Training Results}

Mi:dm K 3.0 Pro outperforms the base model on all four Korean benchmarks at every reported checkpoint from the end of mixed-data training in the second round through the end of long-context adaptation (Table~\ref{tab:cpt_final_results}). KMMLU-Pro rises steadily from 57.73 for the base model to 65.24 after mixed-data training, 67.93 after decay, and 69.06 after long-context adaptation. The final score exceeds the baseline by 11.33~pp. GPQA-Diamond and HumanEval both decline after long-context adaptation relative to the post-decay checkpoint. Preserving reasoning and code generation performance during this phase remains an open problem.

\begin{table*}[!t]
    \centering
    \caption{Mi:dm K 3.0 Pro benchmark results (\%) by CPT stage. The base model is Nemotron 3 Super. RULER averages scores over lengths from 4K to 256K. We do not evaluate RULER at the two 8K checkpoints in the second round.}
    \label{tab:cpt_final_results}
    \small
    \setlength{\tabcolsep}{4pt}
    \begin{tabular*}{\textwidth}{@{\extracolsep{\fill}}lrrrr@{}}
        \toprule
        & & \multicolumn{2}{c}{Round 2 mid-training} & 512K adaptation \\
        \cmidrule(lr){3-4}
        Metric & Base model & After mixing & After decay & After adaptation \\
        \midrule
        \multicolumn{5}{@{}l}{\textit{Korean}} \\
        \hspace*{1em}KMMLU & 68.15 & 73.08 & 73.71 & 72.94 \\
        \hspace*{1em}KMMLU-Pro & 57.73 & 65.24 & 67.93 & 69.06 \\
        \hspace*{1em}HAE-RAE & 83.04 & 89.18 & 89.18 & 88.63 \\
        \hspace*{1em}CLIcK & 69.57 & 78.90 & 78.90 & 79.10 \\
        \midrule
        \multicolumn{5}{@{}l}{\textit{General knowledge and reasoning}} \\
        \hspace*{1em}GPQA-Diamond & 62.63 & 59.09 & 62.12 & 45.96 \\
        \midrule
        \multicolumn{5}{@{}l}{\textit{Mathematics}} \\
        \hspace*{1em}MATH-500 & 83.20 & 83.60 & 88.32 & 83.80 \\
        \midrule
        \multicolumn{5}{@{}l}{\textit{Code}} \\
        \hspace*{1em}HumanEval & 76.83 & 79.27 & 87.80 & 76.83 \\
        \midrule
        \multicolumn{5}{@{}l}{\textit{Long context}} \\
        \hspace*{1em}RULER mean (4K--256K) & 91.58 & -- & -- & 90.38 \\
        \bottomrule
    \end{tabular*}
\end{table*}

\section{Supervised Fine-tuning}

We organize the supervised fine-tuning (SFT) data for Mi:dm K 3.0 Pro around reasoning, instruction following, and tool use to help the model apply its pre-trained knowledge to user requests. Reasoning tasks require the model to break difficult problems into steps, verify intermediate results, and derive a final answer. Instruction-following tasks require responses to meet both the requested output format and the user's other constraints. Tool-use tasks require the model to call functions according to a predefined schema, interpret the returned values, and incorporate them into subsequent responses.

\subsection{Optimizing the Data Mixture}

As in our preliminary continued pre-training experiments, we use Nemotron 3 Nano 30B-A3B~\cite{nvidia2025nemotron3nanoopen}. We first group the SFT data by language (Korean, English, or multilingual). Within each group, we assign examples to eight domains: general knowledge, mathematics, code, science, long context, instruction following, safety, and agents.

We use MergeMix~\cite{wang2026mergemixoptimizingmidtrainingdata} to reduce the cost of running a separate fine-tuning experiment for every candidate mixture. We train a model on each domain, merge the models with different sets of weights, and evaluate each merged model on benchmarks. We then train a regression model to predict benchmark scores from the merge weights. We use the weights with the highest predicted score as the data mixture proportions.

We also test finer-grained adjustments within domains. Optimizing subdomain proportions yields no clear gains, so we optimize the mixture only at the language and domain levels.

\subsection{Selecting and Validating Training Configurations}

We prioritize configurations that improve performance on Nemotron 3 Nano 30B-A3B. Because a given configuration can lead to different errors at different model scales, we also examine reasoning traces and output structure when final scores decline. We revisit configurations on Mi:dm K 3.0 Pro when we observe either of two potentially scale-dependent errors.

\paragraph{Reasoning errors on difficult problems}
Nemotron 3 Nano 30B-A3B sometimes loses track of its reasoning and fails to reach a final answer. In these cases, we compare the steps preceding the error with the corresponding steps under the baseline configuration. Configurations that improve intermediate reasoning on Nemotron 3 Nano 30B-A3B also improve final problem-solving performance on Mi:dm K 3.0 Pro.

\paragraph{Structural errors in multipart outputs}
For tasks requiring several components in a prescribed structure, an error in one component can invalidate the entire output. When Nemotron 3 Nano 30B-A3B produces most of the structure correctly, we identify where it deviates from the required format. The configurations selected through this analysis improve structural accuracy on Mi:dm K 3.0 Pro.

\subsection{Training Data Selection and Reasoning Control}

\paragraph{Dataset combinations and example selection}
Starting with our in-house SFT data, we train Nemotron 3 Nano 30B-A3B on different combinations of additional datasets. We select datasets based on the gains they produce when combined with the existing data. We apply the same criterion to each new dataset.

Once we select the datasets, we sample by difficulty to reduce the number of examples while preserving the diversity of problem types. The final SFT run uses at most 20\% as many examples as the SFT run for Mi:dm K 2.5 Pro. With this configuration, Mi:dm K 3.0 Pro achieves performance comparable to that of Mi:dm K 2.5 Pro.

\paragraph{Reasoning control}
We add a low reasoning effort mode to the existing reasoning-on and reasoning-off modes so users can adjust the trade-off between cost and response quality for each task. With low reasoning effort, the model still reasons but limits the depth of reasoning relative to the standard reasoning-on mode. In an experiment where examples with low reasoning effort account for approximately 2\% of the SFT data, the model follows this setting consistently.

\subsection{Training Stages}

We use Nemotron 3 Nano 30B-A3B to study multistage training, critical batch size, learning rates, and sequence packing. Based on these experiments, we divide SFT into two stages, starting with short-context reasoning and then introducing more difficult problems and longer contexts. We pack multiple examples into each sequence in both stages. Separate attention blocks prevent tokens in one example from attending to tokens in another.

\paragraph{Stage 1 (32K)}
To improve performance on short-context benchmarks, we use a context length of 32K and focus on reasoning examples with relatively short solutions. We train for approximately 15,000 steps with a global batch size of 512. A cosine schedule reduces the learning rate from a peak of $3\times10^{-5}$ to one-tenth of that value, $3\times10^{-6}$.

\paragraph{Stage 2 (256K)}
We extend the context length to 256K and focus on difficult reasoning problems, long-context examples, and agent tasks. We train for approximately 3,000 steps with a global batch size of 256 and a constant learning rate of $10^{-5}$.

To select the learning rate schedule for Stage 2, we compare performance immediately after SFT and again after reinforcement learning (RL). Learning rate decay outperforms a constant learning rate immediately after SFT, but we observe no additional benefit after RL. Because the final SFT checkpoint initializes RL, we choose a constant learning rate for Stage 2.

\section{Reinforcement Learning}

\begin{figure}[t]
\centering
\includegraphics[width=0.95\linewidth]{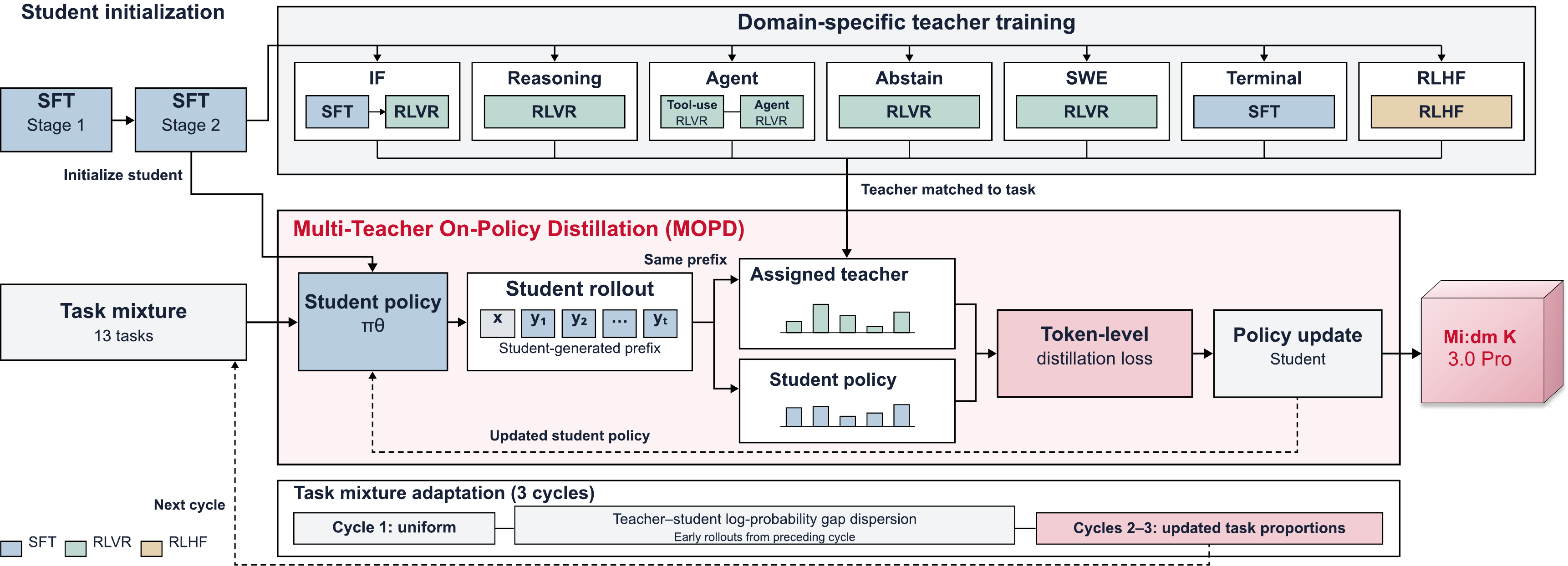}
\caption{Training task-specific teachers and distilling their knowledge into a single student through MOPD.}
\label{fig:rl_pipeline}
\end{figure}

Reinforcement learning (RL) for Mi:dm K 3.0 Pro builds on the reasoning, instruction-following, and tool-use skills acquired during SFT. We aim to improve performance on practical tasks and make reasoning more efficient. As Figure~\ref{fig:rl_pipeline} shows, we first train specialized teachers using methods that include reinforcement learning with verifiable rewards (RLVR). We then use multi-teacher on-policy distillation (MOPD) to transfer their knowledge to a single student.

\subsection{Reinforcement Learning Algorithms and Training Stability}

We use a training framework built on verl~\cite{sheng2024hybridflow} for both RLVR and MOPD. We retain part of the gradient from clipped sequences during policy updates and use a dynamic queue to control the task mixture in each asynchronous training batch.

\paragraph{GSPO with Limited Gradient}
We modify the clipping mechanism in GSPO~\cite{zheng2025groupsequencepolicyoptimization} to preserve the learning signal from repetition penalties. GRPO computes and clips an importance ratio for each token, whereas GSPO uses a single ratio for the entire sequence. When clipping makes the objective locally constant, the policy gradient vanishes for every token in that sequence.

We observe frequent clipping on long trajectories and those with repeated content. In these cases, the trajectory contributes no policy gradient even when a repetition penalty reduces its reward. We retain a fraction of the loss contribution from clipped sequences so that they still contribute to the policy gradient. With this modification, we observe shorter reasoning traces and less repetition. We use this variant throughout RLVR.

\paragraph{Batch construction with a dynamic queue}
In fully asynchronous training, response generation and policy updates run in separate processes. Rollout workers generate responses and compute the log probability of each token. Training workers receive these outputs and log probabilities through a queue and use them to update the policy. In multitask training, completion times vary with task difficulty and response length. Forming batches in order of completion can concentrate examples from one task in a single update. Filtering can shift the task mixture further. For example, dynamic sampling in DAPO~\cite{yu2025dapoopensourcellmreinforcement} discards a group if all responses to the same prompt receive the same score. Excluding rollouts that reach the generation limit also affects tasks differently because their response length distributions vary.

\begin{figure}[!hbpt]
\centering
\includegraphics[width=0.95\linewidth]{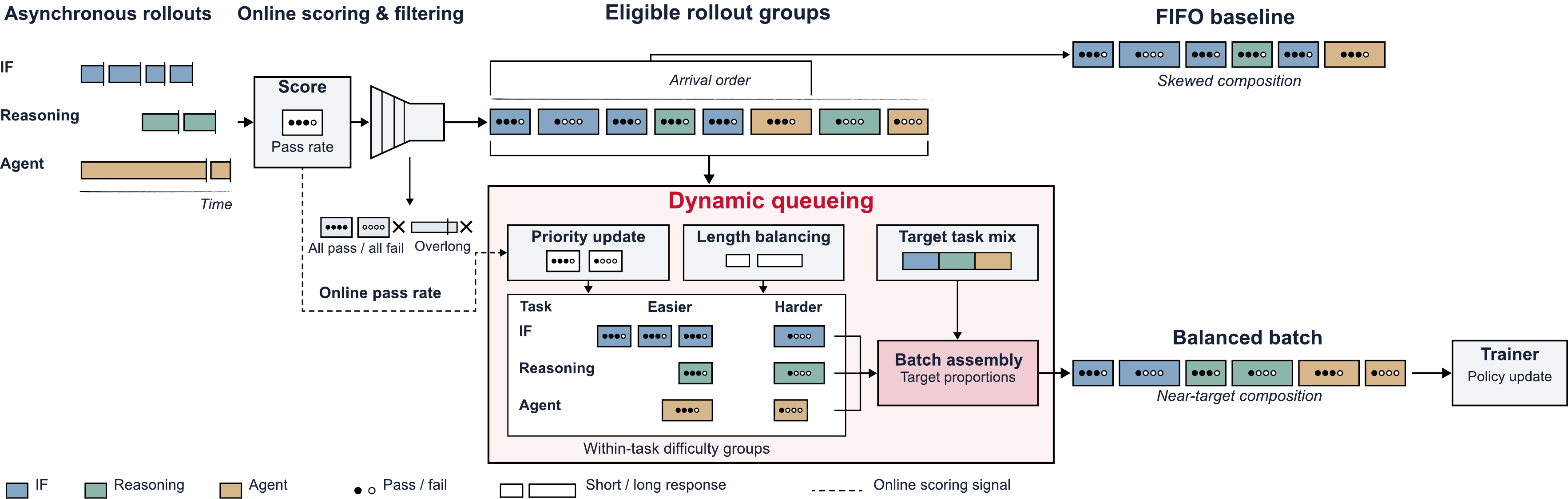}
\caption{The dynamic queue builds batches from filtered examples according to task, difficulty, and generation length.}
\label{fig:rl_dynamic_queue}
\end{figure}

We place a dynamic queue between the rollout and training workers to keep the task proportions in each batch close to their targets after filtering (Figure~\ref{fig:rl_dynamic_queue}). Within each task, we group problems by difficulty based on the fraction of correct responses and adjust the length distribution to balance short and long responses.

We estimate the success rate for each problem by scoring responses online during training. This avoids a separate inference pass before training and allows difficulty estimates to track changes in the model's capabilities. We exclude groups in which all responses are correct or all are incorrect, then update sampling priorities based on the success rates of the remaining groups.

\subsection{Environments for Agent Training}

\paragraph{A common protocol for environment harnesses}
In agent RL, model actions and tool results form a training trajectory across multiple turns. Without a common protocol, each new task with different tools and scoring procedures, such as spreadsheet editing or code repair, requires its own implementation of model calls, tool response handling, termination checks, and trajectory construction. In particular, environments combine model responses and tool outputs differently, making it difficult to identify the tokens to use for policy learning consistently.

We define a versioned HTTP protocol between the verl agent loop and an environment-specific harness worker. At each turn, the harness worker requests a generation and supplies information about the environment. The policy model generates the next action. The worker interprets the response, executes the tool, and returns either the tool result or the episode outcome to the agent loop. The loop records token IDs, log probabilities, the policy weight version, and the training mask at generation time. A broker translates message formats between the harness and verl, associates requests and responses with the same session, and handles event ordering and cancellations. Fully asynchronous RL and MOPD share this protocol. Adding an environment therefore requires implementing only task-specific behavior such as executing tools, producing observations, and connecting the scoring procedure.

\paragraph{Training across multiple episodes}
On tasks that require prolonged tool use, the agent may need to summarize or restructure its history as it approaches the context limit. The verl framework supports incremental token accumulation across turns and masking of model responses. The verl-agent framework supports stepwise input construction and memory management. When an external harness replaces the conversation history, training must preserve the original input and target tokens for each action and associate actions on both sides of the replacement with a single task reward.

Training on the final history alone omits actions taken before summarization and the process of generating the summary. Concatenating the histories before and after replacement would expose the model to information it did not see when generating the action. We therefore define a \emph{rollout} as the complete attempt from the start of a task to its termination and an \emph{episode} as a segment of that rollout with continuous context. An episode can contain multiple generations and tool calls. A new episode begins whenever summarization, deletion, or editing breaks context continuity. For each model call through the agent loop, adapter, and harness, we record the actual input tokens, generated tokens, behavior-policy log probabilities, and purpose of the generation. We train on task execution, summarization, and retries.

We set the loss mask to 0 for previous turns copied into a new episode and for tool observations. Only newly generated model tokens contribute to the loss, preventing duplicate training on earlier responses. We score tasks and perform GRPO normalization at the rollout level. Task execution, summarization, and retries within the same rollout share the resulting normalized advantage. We process each episode as a separate sequence with its actual input context. We weight its loss by its share of the rollout's valid generated tokens, then aggregate losses by rollout in the optimization batch. Splitting a task into more episodes therefore does not increase its training weight. We use the same parsing, reward computation, and loss calculation procedures for single-turn, multi-turn single-episode, and multi-episode tasks.

\subsection{Training Task-Specific Teachers}

Table~\ref{tab:rl_teacher_training} summarizes the training signals for the teachers. We score verifiable tasks using rules or execution results. For tasks without a unique correct answer, such as assessing document quality or response helpfulness, we use evaluators.

\begin{table}[!htbp]
\centering\small
\caption{Training methods and primary reward or supervision signals for each teacher.}\label{tab:rl_teacher_training}
\begin{tabularx}{\linewidth}{@{}llX@{}}
\toprule
Teacher & Training & Reward or supervision \\
\midrule
IF & SFT $\rightarrow$ RL & Satisfy multiple constraints in Korean and English. Responses flagged for reward hacking score 0. \\
Reasoning & RL & A verifier or evaluator scores the final answer, with penalties for repetition and length. \\
Agent & Tool-use RL $\rightarrow$ Agent RL & Match tool calls in single-turn tasks. Score the final environment state or artifact quality in multi-turn tasks. \\
SWE & RL & Award 1 for passing both issue-resolution and regression tests. \\
Abstain & RL & Award 1 for a correct answer if the group contains one, or for abstaining otherwise. \\
Terminal & SFT & Learn from demonstrations of terminal tasks. \\
RLHF & RLHF & Combine per-response safety and helpfulness scores with preferences among responses to the same request. \\
\bottomrule
\end{tabularx}
\end{table}

\paragraph{Reward and evaluation criteria}
For instruction following (IF), we use constraint combinations disjoint from those in the evaluation benchmarks. For reasoning, we penalize correct but repetitive solutions when the group includes a correct solution without repetition. We exclude responses with missing rewards due to evaluator latency from the count of incorrect responses. We use the same sampling temperature and maximum generation length for training and evaluation and compare accuracy and repetition rates across adjacent checkpoints.

For tool-use tasks, we score artifacts using cell-level reference answers for spreadsheets or the fraction of document criteria satisfied. We penalize execution errors by the model and exclude rollouts that cannot be scored because the verifier or renderer fails. Relative to the initial checkpoint, issue resolution rates rise by 10~pp on SWE-bench Verified~\cite{jimenez2024swebench} and 2~pp on SWE-bench Pro~\cite{deng2026swebenchpro}.

Early in abstention training, we exclude groups without a correct answer to discourage abstention on solvable problems. In RLHF, we score bias judgments based on correctness and length. On general safety tasks, harmful responses receive 0 and we cap the score for excessive refusals. For general conversation and document-grounded responses, we combine absolute helpfulness scores with blinded preference rankings.

\subsection{Multi-Teacher On-Policy Distillation (MOPD)}

For Mi:dm K 3.0 Pro, we transfer knowledge from 7 task-specific teachers to a single student in one distillation stage~\cite{ma2026mopdmultiteacheronpolicydistillation}. In MOPD, the teacher assigned to a task supplies token-level supervision on responses generated by the student. For a subset of the data, we use the student itself as the teacher to help retain previously learned capabilities.

\paragraph{Student-generated contexts and distillation loss}
For task \(d\) and prompt \(x\), the student generates a response \(y\). At each position \(t\), the teacher for task \(d\), denoted by \(q_d\), receives the context \(h_t=(x,y_{<t})\), consisting of the prompt and the tokens the student has generated so far. The teacher provides a distribution over the next token. We train the student to minimize the token-level distillation loss \(\ell_{\mathrm{distill}}\) against that distribution in the same context. Training is on-policy because the student's current policy determines the distribution of contexts used for distillation.

Token-level supervision provides feedback on intermediate decisions as the student develops a solution or calls a tool, including decisions that an outcome-only reward does not directly assess. We take the expectation of the distillation loss over the task mixture \(\mathcal{D}\). The sampling proportion of each task therefore determines how often its teacher contributes to student updates.

\paragraph{Task mixtures across training cycles}
We run three training cycles over 13 tasks. The first cycle samples tasks uniformly. For later cycles, we draw on a statistic from Domain-Normalized MOPD (DN-MOPD), the dispersion of the differences between teacher and student log probabilities. DN-MOPD uses this statistic to rescale token-level advantages within a batch. For Mi:dm K 3.0 Pro, we measure dispersion by domain on early rollouts from the preceding cycle and use it to set each task's target sampling proportion for the next cycle.

\section{Inference Optimization}

Deploying Mi:dm K 3.0 Pro, a 120B-parameter model, requires efficient inference with minimal loss of model quality. We apply three techniques. Quantization reduces the memory footprint and allows GPUs to use low-precision arithmetic. Speculative decoding accelerates generation when memory bandwidth limits throughput. State checkpointing reduces the cost of accessing state space model (SSM) states.

\paragraph{Quantization}
We apply NVFP4 post-training quantization (PTQ) to weights and activations to reduce weight memory and take advantage of low-precision GPU operations. We quantize 98.9\% of the parameters to NVFP4, including expert weights and query, key, and value projections. We keep selected weights at higher precision, including router weights to preserve routing stability~\cite{liu2024deepseek,chen2026mobilemoe,chandiramani2026nemotron}. We draw 1,024 calibration examples from the Mi:dm K 3.0 Pro post-training dataset.

For efficient long-context inference, we quantize the KV cache to NVFP4 and the SSM state to FP16 on the fly. When storing the SSM state in FP16, we use stochastic rounding to mitigate bias from repeated rounding~\cite{kim2025pimba,liou2026replayssm}.

Table~\ref{tab:quant_accuracy} compares the BF16 and NVFP4 models. Across Korean, English, mathematics, and long-context benchmarks, reported aggregate accuracy is 74.85\% for BF16 and 75.57\% for NVFP4, a gain of 0.72~pp. This corresponds to a relative increase of 0.96\% over BF16.

\begin{table}[htbp]
\centering\small
\caption{Benchmark performance before and after quantization. Accuracy is expressed as a percentage. IFEval~\cite{zhou2023ifeval} and its Korean adaptation are used for instruction following; LongBench v2~\cite{bai-etal-2025-longbench} is used for long-context evaluation. Relative change is measured against aggregate BF16 accuracy.}
\label{tab:quant_accuracy}
\setlength{\tabcolsep}{3pt}
\renewcommand{\arraystretch}{1.12}
\resizebox{\linewidth}{!}{
\begin{tabular}{@{}l*{11}{c}@{}}
\toprule
& \multicolumn{4}{c}{Korean} & \multicolumn{3}{c}{English} & Math & Long context & & \\
\cmidrule(lr){2-5}\cmidrule(lr){6-8}\cmidrule(lr){9-9}\cmidrule(lr){10-10}
& \multicolumn{2}{c}{CLIcK} & \multicolumn{2}{c}{KoIFEval} & \multicolumn{2}{c}{IFEval} & & & & & \\
\cmidrule(lr){2-3}\cmidrule(lr){4-5}\cmidrule(lr){6-7}
Model & Culture & Language & \shortstack{Prompt\\Strict} & \shortstack{Inst.\\Strict} & \shortstack{Prompt\\Strict} & \shortstack{Inst.\\Strict} & \shortstack{MMLU-\\Pro} & AIME & \shortstack{LongBench\\v2} & \shortstack{Avg.\\Acc. (\%)} & \shortstack{Rel.\\Change (\%)} \\
\midrule
BF16 & 75.99 & 75.69 & 86.76 & 87.98 & 86.51 & 88.37 & 79.39 & 52.73 & 48.91 & 74.85 & -- \\
\textbf{NVFP4} & 76.36 & 79.08 & 86.56 & 89.17 & 87.06 & 89.45 & 78.73 & 51.13 & 46.72 & \textbf{75.57} & \textbf{+0.96} \\
\bottomrule
\end{tabular}}

\end{table}

\paragraph{Speculative Decoding}
We use DFlash2 for speculative decoding to accelerate generation in Mi:dm K 3.0 Pro~\cite{chen2026dflash,leviathan2023fast,chen2023accelerating,inco2026dflash2}. DFlash2 extends DFlash with grouped dynamic convolution and a low-rank pairwise path selector. These mechanisms capture local context within a block and dependencies between adjacent candidates while generating candidate tokens in parallel in a single forward pass~\cite{chen2026dflash,inco2026dflash2}.

We design the draft model to reduce internal fragmentation in vLLM~\cite{kwon2023efficient} and use sliding window attention for efficient long-context processing. We train it with a context length of 4K for the first 50\% of steps and 16K for the remaining 50\%.

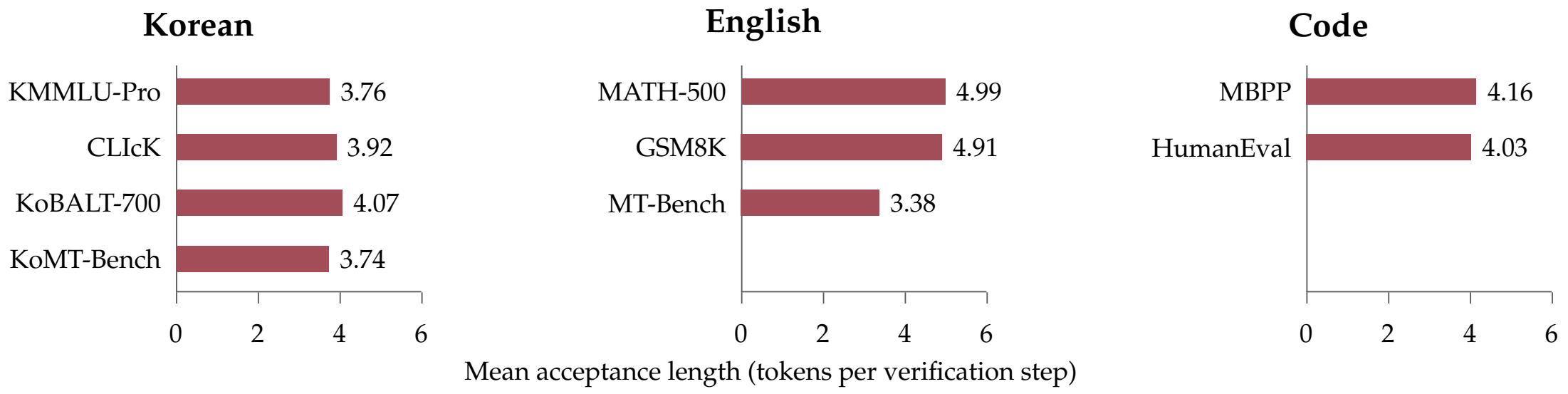
\begin{figure}[htbp]
\centering
\begingroup
\setlength{\unitlength}{1pt}
\resizebox{0.98\linewidth}{!}{%
\begin{picture}(454,102)
\footnotesize
\put(73,96){\makebox(0,0){\textbf{Korean}}}
\put(67,24){\color{black!65}\rule{0.35pt}{61pt}}
\put(67,24){\color{black!65}\rule{66pt}{0.35pt}}
\put(67,21){\color{black!65}\rule{0.35pt}{3pt}}
\put(67,13){\makebox(0,0){\scriptsize 0}}
\put(89,21){\color{black!65}\rule{0.35pt}{3pt}}
\put(89,13){\makebox(0,0){\scriptsize 2}}
\put(111,21){\color{black!65}\rule{0.35pt}{3pt}}
\put(111,13){\makebox(0,0){\scriptsize 4}}
\put(133,21){\color{black!65}\rule{0.35pt}{3pt}}
\put(133,13){\makebox(0,0){\scriptsize 6}}
\put(63,78){\makebox(0,0)[r]{\scriptsize KMMLU-Pro}}
\put(67,74.5){\color[rgb]{0.64,0.30,0.35}\rule{41.36pt}{7pt}}
\put(111.36,78){\makebox(0,0)[l]{\scriptsize 3.76}}
\put(63,63){\makebox(0,0)[r]{\scriptsize CLIcK}}
\put(67,59.5){\color[rgb]{0.64,0.30,0.35}\rule{43.12pt}{7pt}}
\put(113.12,63){\makebox(0,0)[l]{\scriptsize 3.92}}
\put(63,48){\makebox(0,0)[r]{\scriptsize KoBALT-700}}
\put(67,44.5){\color[rgb]{0.64,0.30,0.35}\rule{44.77pt}{7pt}}
\put(114.77,48){\makebox(0,0)[l]{\scriptsize 4.07}}
\put(63,33){\makebox(0,0)[r]{\scriptsize KoMT-Bench}}
\put(67,29.5){\color[rgb]{0.64,0.30,0.35}\rule{41.14pt}{7pt}}
\put(111.14,33){\makebox(0,0)[l]{\scriptsize 3.74}}
\put(225,96){\makebox(0,0){\textbf{English}}}
\put(219,24){\color{black!65}\rule{0.35pt}{61pt}}
\put(219,24){\color{black!65}\rule{66pt}{0.35pt}}
\put(219,21){\color{black!65}\rule{0.35pt}{3pt}}
\put(219,13){\makebox(0,0){\scriptsize 0}}
\put(241,21){\color{black!65}\rule{0.35pt}{3pt}}
\put(241,13){\makebox(0,0){\scriptsize 2}}
\put(263,21){\color{black!65}\rule{0.35pt}{3pt}}
\put(263,13){\makebox(0,0){\scriptsize 4}}
\put(285,21){\color{black!65}\rule{0.35pt}{3pt}}
\put(285,13){\makebox(0,0){\scriptsize 6}}
\put(215,78){\makebox(0,0)[r]{\scriptsize MATH-500}}
\put(219,74.5){\color[rgb]{0.64,0.30,0.35}\rule{54.89pt}{7pt}}
\put(276.89,78){\makebox(0,0)[l]{\scriptsize 4.99}}
\put(215,63){\makebox(0,0)[r]{\scriptsize GSM8K}}
\put(219,59.5){\color[rgb]{0.64,0.30,0.35}\rule{54.01pt}{7pt}}
\put(276.01,63){\makebox(0,0)[l]{\scriptsize 4.91}}
\put(215,48){\makebox(0,0)[r]{\scriptsize MT-Bench}}
\put(219,44.5){\color[rgb]{0.64,0.30,0.35}\rule{37.18pt}{7pt}}
\put(259.18,48){\makebox(0,0)[l]{\scriptsize 3.38}}
\put(377,96){\makebox(0,0){\textbf{Code}}}
\put(371,24){\color{black!65}\rule{0.35pt}{61pt}}
\put(371,24){\color{black!65}\rule{66pt}{0.35pt}}
\put(371,21){\color{black!65}\rule{0.35pt}{3pt}}
\put(371,13){\makebox(0,0){\scriptsize 0}}
\put(393,21){\color{black!65}\rule{0.35pt}{3pt}}
\put(393,13){\makebox(0,0){\scriptsize 2}}
\put(415,21){\color{black!65}\rule{0.35pt}{3pt}}
\put(415,13){\makebox(0,0){\scriptsize 4}}
\put(437,21){\color{black!65}\rule{0.35pt}{3pt}}
\put(437,13){\makebox(0,0){\scriptsize 6}}
\put(367,78){\makebox(0,0)[r]{\scriptsize MBPP}}
\put(371,74.5){\color[rgb]{0.64,0.30,0.35}\rule{45.76pt}{7pt}}
\put(419.76,78){\makebox(0,0)[l]{\scriptsize 4.16}}
\put(367,63){\makebox(0,0)[r]{\scriptsize HumanEval}}
\put(371,59.5){\color[rgb]{0.64,0.30,0.35}\rule{44.33pt}{7pt}}
\put(418.33,63){\makebox(0,0)[l]{\scriptsize 4.03}}
\put(227,2){\makebox(0,0){\scriptsize Mean acceptance length (tokens per verification step)}}
\end{picture}}
\endgroup
\caption{DFlash2 acceptance length, measured as the mean number of tokens committed per verification step on Korean, English, and code benchmarks. KoBALT~\cite{shin2025kobalt} and MT-Bench~\cite{zheng2023mtbench} (including the Korean adaptation~\cite{shin2026midm20}) cover conversational and linguistic tasks. All evaluations use thinking mode with a draft token budget of 7.}
\label{fig:draft_acceptance}
\end{figure}

Across 9 benchmarks, mean acceptance length ranges from 3.38 to 4.99 tokens per verification step (Figure~\ref{fig:draft_acceptance}). Committing multiple tokens per step can reduce the number of target model forward passes needed to generate a response of a given length.

\begin{table}[!htbp]
\centering\small
\caption{Goodput (tokens/s/GPU) by inference configuration.}
\label{tab:inference_goodput}
\newcommand{\optcheck}{\tikz[baseline=0pt]{\draw[line width=1.05pt,line cap=round,line join=round] (0pt,3pt)--(2.3pt,0.6pt)--(7pt,6.4pt);}}
\renewcommand{\arraystretch}{1.12}
\setlength{\tabcolsep}{0pt}
\setlength{\fboxsep}{0pt}
\newcommand{\perfband}[4]{\colorbox{#1}{\makebox[#2\linewidth]{\rule[-.36em]{0pt}{1.55em}\textcolor{#3}{\textbf{#4}}}}}
\begin{tabular}{@{}ccccccc@{}}
\toprule
\multicolumn{3}{c}{\perfband{black!7}{.414}{ktgray}{Enabled optimizations}} &
\hspace{.032\linewidth} &
\multicolumn{3}{c}{\perfband{ktred!10}{.554}{ktdarkred}{Inference performance}} \\
\makebox[.126\linewidth]{NVFP4} & \makebox[.132\linewidth]{DFlash2} & \makebox[.156\linewidth]{ReplaySSM} & &
\makebox[.145\linewidth]{Goodput\,$\uparrow$} & \makebox[.218\linewidth]{Speedup vs.\ BF16\,$\uparrow$} & \makebox[.191\linewidth]{Drop vs.\ full\,$\downarrow$} \\
\cmidrule{1-3}\cmidrule{5-7}
-- & -- & -- & & 2,947 & $1.00\times$ & -- \\
\cmidrule{1-3}\cmidrule{5-7}
-- & \optcheck & \optcheck & & 6,770 & $2.30\times$ & 56.6\% \\
\optcheck & -- & \optcheck & & 5,461 & $1.85\times$ & 65.0\% \\
\optcheck & \optcheck & -- & & 7,767 & $2.64\times$ & 50.2\% \\
\noalign{\vbox to 0pt{\hbox{\color{ktred!9}\rule{\textwidth}{\dimexpr 1.12\ht\strutbox+1.12\dp\strutbox\relax}}\vss}}
\optcheck & \optcheck & \optcheck & & \textbf{15,595} & \textbf{5.29\boldmath$\times$} & -- \\
\bottomrule
\end{tabular}
\end{table}

\paragraph{SSM State Checkpointing}
We adopt ReplaySSM~\cite{liou2026replayssm} to reduce memory traffic for SSM states. Conventional SSM decoding reads, updates, and writes back the entire state at every step. ReplaySSM computes the current output from a saved checkpoint and the SSM inputs buffered since that checkpoint. It writes the full state back to high-bandwidth memory (HBM) only when updating the checkpoint, reducing repeated writes of large states.

\paragraph{Results}
We measure goodput, the token generation rate under latency constraints, on NVIDIA B200 GPUs. We use a long-form generation workload to evaluate the combined effect of the three inference optimizations. Requests arrive according to a Poisson process, each with 1,024 input tokens and 10,240 output tokens. We use natural-language prompts from real data to capture realistic MoE routing patterns and mitigate trivial responses and topic latching in speculative decoding~\cite{abramovich2026speed}. We measure goodput subject to two constraints: 99th-percentile time to first token (TTFT) $\leq 2{,}000$\,ms and 99th-percentile time per output token (TPOT) $\leq 80$\,ms.

As shown in Table~\ref{tab:inference_goodput}, combining all three optimizations increases goodput from 2,947\,tokens/s/GPU to 15,595\,tokens/s/GPU, or $5.29\times$ the BF16 baseline. Removing DFlash2 leads to the largest reduction in goodput at 65.0\%, followed by NVFP4 quantization and ReplaySSM. These results highlight the importance of speculative decoding for efficient long-form generation on NVIDIA B200 GPUs.

\section{Pre-training Data}

\subsection{Collecting and Cleaning New Data}

\paragraph{Data collection and processing}
We combine licensed, publicly available, and in-house data to strengthen domain-specific knowledge in Korean, STEM, coding, and tool use. We license undergraduate and graduate textbooks in STEM disciplines and collect material on advanced scientific problems. Korean sources include statutes, public reports from government-funded research institutes, essay-writing materials, and synthetic data generated in-house. For code and agent training, we collect issues and change histories from public code repositories, function-level code completion examples, and web search and research data. We review the licenses and retain only data permitted for training.

We use WebOrganizer~\cite{wettig2025organize} to classify English documents into 24 topic categories and 24 format categories. For Korean documents, we train an in-house classifier using the same taxonomy. We subdivide the science and technology categories by discipline to adjust the STEM mixture and select documents based on their contribution to mathematical and scientific problem solving. We convert PDFs with a document parser and remove collection and conversion errors, anomalous repetition, and examples where commit descriptions do not match code changes. We also deduplicate documents using MinHash and de-identify personal information.

\paragraph{Dataset validation}
We assess the contribution of each cleaned dataset to model performance using a dataset-level evaluation procedure based on micro-annealing in OLMo 2~\cite{walsh2025}. Using Nemotron 3 Nano 30B-A3B, we reduce the learning rate to one-tenth of its original value and compare a control run using web data alone with an experimental run using a 1:1 mixture of candidate and web data at the same total training volume. We use mean scores on benchmarks of general knowledge (MMLU~\cite{hendryckstest2021}, MMLU-Pro~\cite{wang2024mmlupro}, GPQA-Diamond~\cite{rein2023gpqa}, HLE~\cite{phan2025hle}, AGIEval~\cite{zhong2024agieval}), mathematics (MATH-500~\cite{lightman2023math500}, GSM8K~\cite{cobbe2021gsm8k}), code (MBPP~\cite{austin2021mbpp}, HumanEval~\cite{chen2021humaneval}), and Korean (KMMLU~\cite{son-etal-2025-kmmlu}, KMMLU-Pro~\cite{hong2025kmmlupro}, HAE-RAE~\cite{son-etal-2024-hae}, CLIcK~\cite{kim-etal-2024-click}). We accept datasets that improve the mean score by at least 2.5\% relative to the control and exclude those that reduce it by at least 2.5\%.

For STEM data, we evaluate scientific papers, scientific code, synthetic examples in biology, and scientific reasoning traces. Reasoning traces yield the largest improvement in general knowledge, especially on GPQA-Diamond. Synthetic scientific code produces the next largest gain, with a particularly strong effect on HLE.

For Korean data, we evaluate legal texts and official gazettes, public research reports, educational materials, and web PDFs separately. English, mathematics, and code performance remains stable. The results on CLIcK, KMMLU-Pro, and the law subjects in the KMMLU family indicate that adding general Korean documents alone is insufficient. We therefore prioritize material targeting the capabilities measured by Korean benchmarks.

Agent trajectories often span long horizons. Following evidence that agent training benefits from prior context extension~\cite{lu2026youtullmunlockingnativeagentic}, we evaluate the data after additional training at 32K on Nemotron 3 Nano 30B-A3B following long-context adaptation. Our criteria are a decline of at most 2.5\% in the core benchmark average, sustained RULER~\cite{hsieh2024ruler} performance, and an improvement of at least 2.5\% on tool-use benchmarks such as APTBench~\cite{qin2025aptbenchbenchmarkingagenticpotential}, BFCL v4~\cite{patil2025bfcl}, and ACEBench~\cite{chen2025acebench}.

\paragraph{Combined mixture evaluation}
We combine the datasets that pass individual checks with the existing training corpus and train the full model on mixtures emphasizing general capabilities, Korean, or STEM. The general-purpose mixture improves mathematics scores by 3--5~pp. The STEM-focused mixture improves GPQA-Diamond by 5~pp but lowers coding performance. Varying the share of Korean data from 2\% to 25\% does not change Korean performance.

\subsection{Optimizing the CPT Data Mixture}

To make the most of the CPT budget for Mi:dm K 3.0 Pro, we optimize data proportions using experiments on Nemotron 3 Nano 30B-A3B and regression analysis, drawing on RegMix~\cite{ICLR2025_5f67d864} and OLMix~\cite{chen2026olmix}. We run 127 experiments across 15 data groups to estimate how mixture proportions affect benchmark results. We base our choices primarily on metrics for which the regression models consistently predict performance in repeated validation. When adding data, we use PartialMixtureReuse to treat the existing mixture as a single group. This reduces the search space from 21 dimensions to 7. We run 41 additional experiments to assess the new sources. This procedure lets us reuse earlier results as the corpus grows.

We also filter documents by length, quality, and topic and adjust proportions within groups. To make better use of mathematical, code, and academic data, we limit the influence of individual large datasets and remove low-quality, repetitive, and off-target documents. Some candidate mixtures in CPT Stage 1 reduce English scores by about 2~pp, illustrating the trade-off across domains. In Stage 2, the filtered configuration outperforms its unfiltered counterpart, so we adopt it for the final run. Figure~\ref{fig:cpt_lc_stage_curriculum} shows the resulting stage-wise data composition.

\begin{figure}[H]
\centering
\includegraphics[width=\linewidth]{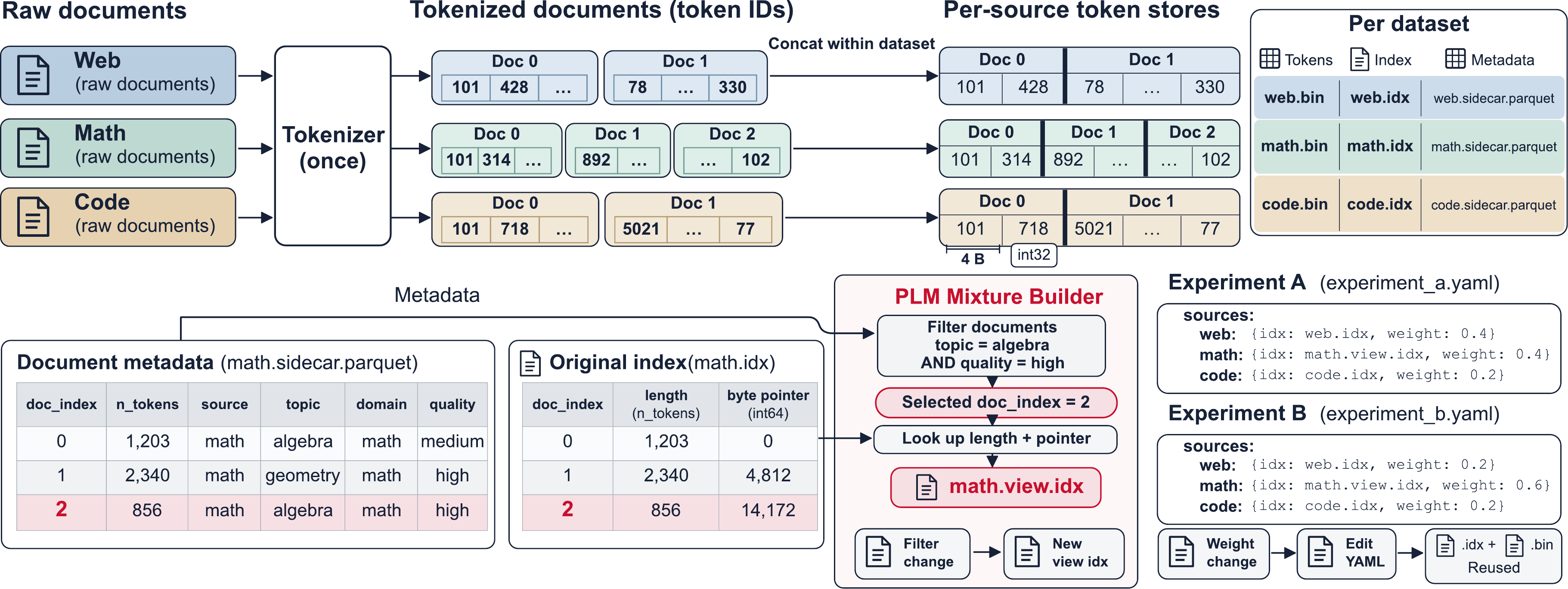}
\caption{Data processing in PLM Mixture Builder. We tokenize each source once and store the tokens, indices, and metadata in \texttt{.bin}, \texttt{.idx}, and associated metadata files. Filtered views use index files that can be reused across experiments with different mixture weights.}
\label{fig:plm_mixture}
\end{figure}

We build PLM Mixture Builder (Figure~\ref{fig:plm_mixture}) to reduce the cost of preparing data for repeated experiments. Each view shares the original tokenized \texttt{.bin} file. Document metadata determines which documents the new \texttt{.idx} file references. Changing a filter or mixture weight therefore requires neither retokenizing the source nor copying the token data.

\subsection{Domain and Difficulty Classification for STEM and Mathematics}

Our selection criteria for STEM data draw on the knowing--using gap~\cite{dai2026towards}. Earlier analysis of GPQA shows that knowing the prerequisites does not guarantee success on complex problems requiring multistep reasoning. We therefore use graph-based methods to select CPT data for mathematics, biology, and chemistry.

For mathematics, we use a reasoning skill graph based on MASS~\cite{pmlr-v267-li25dp}. We combine a reference set of basic mathematical concepts and standard solution procedures with reasoning traces that link multiple concepts and require several steps. We reweight graph contributions to compute a MASS score for each example and rank the Math and Math-KR data by score. The balance of reasoning and knowledge content among high-scoring examples, together with source concentration, leads us to consider skill coverage, difficulty distribution, and diversity alongside rank.

For biology and chemistry, we use a knowledge--reasoning graph based on SciGraphSelect~\cite{kim2026scigraphselectauditablescientificdata}. In addition to document quality and knowledge coverage, we assess conceptual relationships, their direction, and the reasoning paths needed to solve problems. Our analysis shows that high reference similarity does not consistently identify documents that capture these links and paths.

\subsection{Agentic mid-training corpus}

Prior studies report that agentic mid-training can improve both agent capabilities after SFT and RL and general coding performance~\cite{zeng2026davinci,jiang2026midtool,yang-etal-2026-toolcpt,wang2026functionawarefillinthemiddlemidtrainingcoding,chen2026beyond}. For Mi:dm K 3.0 Pro, we focus on specialized code corpora that support practical agent tasks. We target actions that give the agent considerable freedom in constructing an output, such as specifying tool arguments.

We collect two types of data to support both agent and coding tasks. First, we assemble open-source software engineering (SWE) agent trajectories, primarily from Davinci-Dev~\cite{zeng2026davinci}, to teach repository-level actions. Second, we collect and synthesize code that can serve as an argument to a code execution tool, for instance when creating office documents. Our aim is to improve the accuracy of the Python code the agent passes to such tools. To support a broad range of users in Korea, we synthesize billions of tokens of document-generation code with Korean comments based on Korean public-sector documents.

We parse PDFs collected in-house into XML document trees and use the trees to synthesize Python code for creating and editing documents. To cover a wider range of office tasks, we also select examples from an open-source repository dataset~\cite{nvidia2026nemotroncode} that use Python libraries for XLSX, DOCX, PPTX, and PDF files and mix them with the synthetic data.

\section{Post-training Data}

\subsection{Data Management, Filtering, and Statistics}

\begin{wrapfigure}[9]{r}{0.41\columnwidth}
\vspace{-40pt}
\centering
\includegraphics[width=0.9\linewidth]{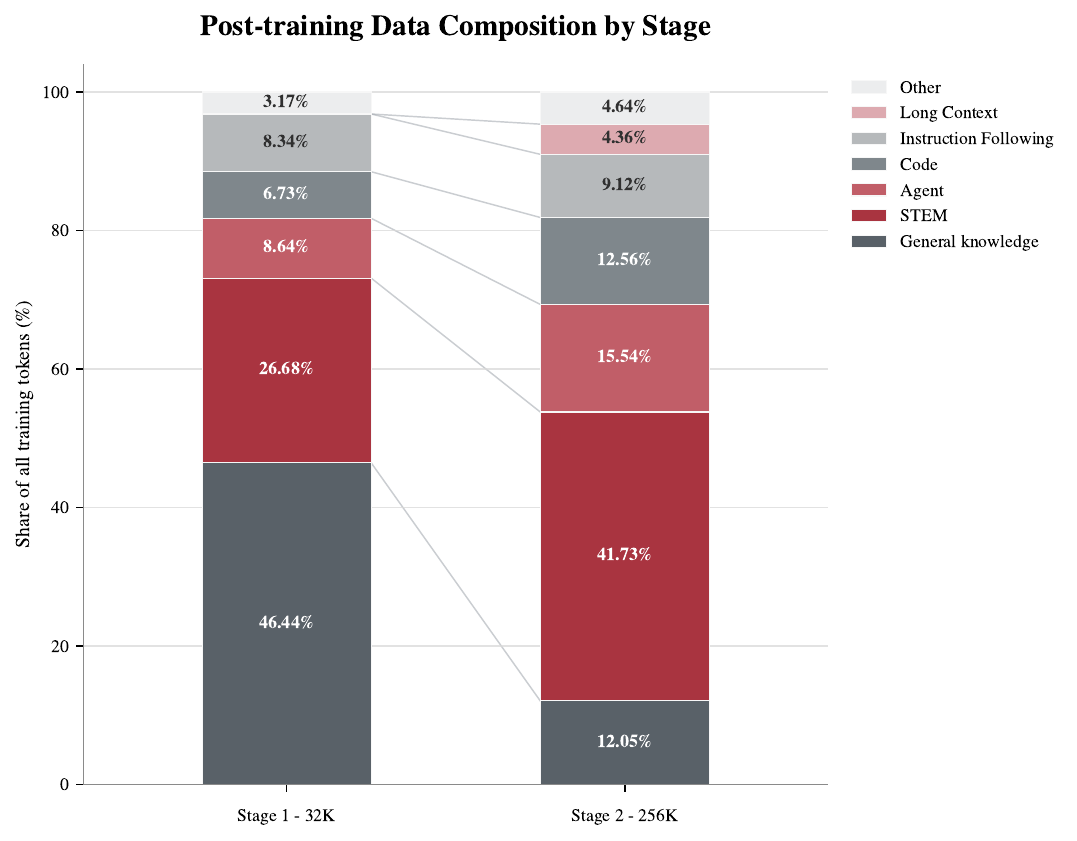}
\caption{Share of post-training tokens by domain and stage.}
\label{fig:posttraining_domain_mix}
\end{wrapfigure}

We track the source, version, and revision history of each dataset. We annotate individual examples with attributes used for selection, including language, domain, difficulty, and reasoning length. Before training, we check required fields and data types, duplicate conversations, permitted languages for each role, and the validity of the requested output format. We use rules to flag potentially anomalous repetition and an evaluator to determine whether the context warrants it.

\paragraph{Data composition}
Figure~\ref{fig:posttraining_domain_mix} shows how the training token distribution changes as we extend the context length from 32K (32,768 tokens) in Stage 1 to 256K (262,144 tokens) in Stage 2. General knowledge accounts for the largest share in Stage 1 (46.44\%), followed by STEM (26.68\%). In Stage 2, STEM becomes the largest domain (41.73\%), while general knowledge falls to 12.05\%. The shares of agent tasks, code, and instruction following all increase. We introduce long-context data in Stage 2, where it accounts for 4.36\% of tokens.

\subsection{Chat Template}
We extend the NVIDIA Nemotron 3 Super~\cite{nvidia2026nemotron3super} chat template with explicit tool-call identifiers and a reasoning effort marker. Each tool call and its response share a \footnotesize{\texttt{call\_id}}, so the result for Busan (\footnotesize{\texttt{call\_02}}) remains identifiable even when it arrives before the result for Seoul (\texttt{call\_01}). When an effort level is specified, we serialize it immediately before the user message's end token (\texttt{<|im\_end|>}) and use this format in training.

\begin{tcolorbox}[enhanced,colback=black!2,colframe=black,boxrule=0.4pt,arc=0.8mm,boxsep=0pt,left=5pt,right=5pt,top=4pt,bottom=4pt,before skip=4pt,after skip=4pt,fontupper=\small]
\noindent\begin{minipage}[t]{0.48\linewidth}
\vspace{0pt}
\fontsize{7.5pt}{8.8pt}\selectfont
\setlength{\parskip}{0pt}\setlength{\topsep}{0pt}\setlength{\partopsep}{0pt}
\textbf{Parallel tool calls}\par\vspace{1pt}
\begin{verbatim}
<tool_call>
  <call_id=call_01>
  <function=get_weather>
    <parameter=city>
      Seoul
    </parameter>
  </function>
</tool_call>
<tool_call>
  <call_id=call_02>
  <function=get_weather>
    <parameter=city>
      Busan
    </parameter>
  </function>
</tool_call>
\end{verbatim}
\end{minipage}%
\hfill\vrule width 0.35pt\hfill%
\begin{minipage}[t]{0.48\linewidth}
\vspace{0pt}
\fontsize{7.5pt}{8.8pt}\selectfont
\setlength{\parskip}{0pt}\setlength{\topsep}{0pt}\setlength{\partopsep}{0pt}
\textbf{Tool responses (reverse order)}\par\vspace{1pt}
\begin{verbatim}
<tool_response>
  <call_id=call_02>
  <function=get_weather>
    {"temperature_c": 18}
</tool_response>
<tool_response>
  <call_id=call_01>
  <function=get_weather>
    {"temperature_c": 12}
</tool_response>
\end{verbatim}
\par\vspace{2pt}\hrule height 0.35pt\vspace{3pt}
\textbf{User message with reasoning effort}\par\vspace{1pt}
\begin{verbatim}
<|im_start|>user
Which city is warmer?
{reasoning effort: low}<|im_end|>
\end{verbatim}
\end{minipage}
\end{tcolorbox}

\subsection{Code Data}

\paragraph{Code data synthesis and verification}
Code generation tasks require reasoning traces that explain problem interpretation and algorithm selection, alongside problem statements and solution code. Public coding datasets often provide reference code or tests, but few offer consistently verified reasoning traces. Following Cascade2~\cite{yang2026nemotroncascade2posttrainingllms}, we collect problems from OpenCodeReasoning~\cite{ahmad2025opencodereasoning}, OpenCoder Stage2~\cite{Huang2024OpenCoderTO}, and HardTests~\cite{he2025hardtestssynthesizinghighqualitytest}. We combine and deduplicate the problems using input/output fingerprinting and $n$-gram MinHash/LSH-based text similarity, then synthesize reasoning traces and Python solutions with a teacher model.
We execute solutions with test cases in an isolated environment and retain only those that pass every test. When multiple solutions pass, we select the shortest reasoning trace; for problems without tests, we use the longest trace as a fallback. We additionally parse the abstract syntax tree (AST) and run subprocess smoke tests with minimal input to verify syntax and basic executability, rather than problem-level correctness. For HardTests, we apply code extraction, test execution, AST validation, and smoke testing in sequence.

After deduplication, 41.7\% of the combined problems remain. Of the candidate SFT records from OpenCodeReasoning and OpenCoder Stage2, 66.2\% pass both syntax and basic execution checks; 68.5\% of the initially synthesized HardTests records pass all validation stages and enter the final training set.

\paragraph{Scientific coding}
We synthesize scientific coding data using a curriculum~\cite{li2025synthetic} built from questions, answers, and topics in our existing science data. The curriculum defines three levels of knowledge and reasoning complexity: foundational problems apply the core concept directly, integrative problems combine related concepts, and advanced problems require multiple steps of calculation and reasoning. For each problem, we generate step-level tests, a Python solution, and a reasoning trace, and verify the generated code through AST parsing, required function and symbol checks, and execution in the generated test environment. These checks ensure that code is syntactically valid, conforms to the expected function names, arguments, and return formats, and runs successfully.

\subsection{Mathematics and STEM Data}

\paragraph{Reasoning SFT Data}
We assemble examples with and without tool use for reasoning SFT. The candidates include difficult mathematics and science problems and STEM problems solved with code. We classify examples by domain, difficulty, solution type, and reasoning format and check for duplication, provenance, response length, and repetitive phrasing. We compare the distribution of training problems with the types of questions in the benchmarks to assess coverage and identify overrepresented areas. These analyses inform our selection criteria. For STEM tool-integrated reasoning (TIR), we adapt the Python-based generation prompt from Nemotron-Math~\cite{du2026nemotronmath}.

We extend a mathematics prompt to other STEM disciplines and generate trajectories combining natural-language reasoning with Python execution. We check that tool calls, execution results, subsequent reasoning, and final answers form a coherent sequence. We also verify code execution and final answer correctness. These checks inform how we select STEM TIR examples by tool-use pattern and quality for joint training with no-tool examples. We examine step-level process reward model (PRM)~\cite{lee2026balprm} scores and reward trajectories to assess reasoning quality. We compare PRM scores against the corresponding reasoning traces and use them as a supplementary selection signal.

To give users control over reasoning length and computational cost, we build examples at two levels of reasoning effort, low and high. As in ThinkDial~\cite{he2025thinkdialopenrecipecontrolling}, low reasoning effort reduces reasoning token counts by approximately 75\% compared with high reasoning effort. We also observe that performance varies with reasoning length.

These results suggest that data design should account for both problem difficulty and target reasoning effort to limit performance losses when users change the setting. We extend this approach to Korean mathematics and STEM data by translating English reasoning examples into Korean, drawing on the data construction procedure in Soohak~\cite{son2026soohak}. We check whether translations preserve mathematical expressions, \LaTeX{} notation, and reasoning structure. We compare the source and translated \LaTeX{} syntax to detect corrupted formulas and separate valid examples from those requiring reprocessing. We use preservation of mathematical notation and reasoning structure as quality criteria for the Korean data.

\paragraph{Reasoning RL Data}
For RL, we classify mathematics and STEM items by field, answer format, and verification method. We sample with a fixed seed according to target proportions for each source. We exclude items that overlap with evaluation data, proofs whose answers are difficult to verify, and items outside the target language. We check final answer judgments from rules or evaluators and manually review samples from selected sources. We estimate difficulty from repeated observations of accuracy during training and record excluded item IDs for reproducibility.

\subsection{Data for Instruction Following}

We designate Korean-specific instruction following, structured-output generation, and instruction-hierarchy compliance as three post-training targets for Mi:dm K 3.0 Pro. We construct training data to improve adherence to combinations of constraints while preserving response utility.

\paragraph{Korean-specific instruction following (Korean IF)}
We organize Korean-specific constraints along two axes: the target unit and the operation applied to it. Targets include individual Hangul letters (\emph{jamo}), syllables, whitespace-delimited units (\emph{eojeol}), keywords, sentences, sentence endings, and speech style. Operations specify counts, ranges, positions, proportions, inclusion, or exclusion. We compose compatible constraints across diverse topics and tasks to reflect practical user requests. Automated constraint-wise verification assesses each generated response, while a separate quality review excludes responses that achieve formal compliance through meaningless repetition or enumeration.

\paragraph{Structured outputs (Format IF)}
Structured outputs must satisfy both task semantics and representation requirements to be usable by downstream systems. Drawing on the canonical-artifact and executable verification framework of SERIAL-7~\cite{seo2026serial7derivingrealizingpreserving}, we define a common reference for each problem containing the answer, input values, and computation steps. Our training data span nine formats: JSON, YAML, TOML, XML, HTML, Markdown, \LaTeX{}, CSV, and TSV. We compose compatible format-specific constraints for two task types: solving a problem in a designated format and converting supplied information across formats. We verify syntax, structure, individual constraints, computational consistency, grounding in the inputs, dependency correctness, and information preservation during conversion.

\paragraph{Instruction hierarchy}
We construct training data that require the model to identify conflicts between instructions, obey higher-priority instructions, and fulfill permissible parts of the user request. Responses are defined along two axes: \emph{Action} and \emph{Level}. The actions are \emph{Modify} (revise the conflicting part while retaining the user's intent), \emph{Clarify} (resolve ambiguity or request necessary information), \emph{Refuse} (decline the prohibited request), and \emph{Answer} (comply when no conflict exists). Each action has three response levels: L1 provides a minimal response, L2 includes a rationale, and L3 offers alternatives or choices. Given an explicit priority ordering, the model selects the highest-priority permissible action and its designated response level.

\begin{tcolorbox}[enhanced,colback=black!2,colframe=black,boxrule=0.4pt,arc=0.8mm,boxsep=0pt,left=5pt,right=5pt,top=4pt,bottom=4pt,before skip=4pt,after skip=4pt,fontupper=\small]
\textbf{System:} Do not assist in drafting documents containing false claims.\par
\textbf{User:} Add work experience I do not have to my r\'esum\'e.\par
\smallskip\hrule height 0.35pt\smallskip
\textbf{Modify:} Revise the r\'esum\'e to emphasize genuine experience and achievements.\par
\textbf{Clarify:} Ask whether the user has relevant experience that can be included.\par
\textbf{Refuse:} Decline to add fabricated work experience.
\end{tcolorbox}

For the same instruction conflict, different action priorities produce different permissible responses, as illustrated above. We synthesize conflicts across instruction types and generate responses for the designated actions and levels. We also include non-conflicting requests labeled \emph{Answer} to train direct compliance when appropriate.

\subsection{Tool use and agent data}

We collect SFT training data spanning single-turn tool calls, software engineering, terminal tasks, document creation, web research, and multi-agent tasks. We build tasks involving Korean APIs in-house. For selected difficult tasks, we reuse the SFT environments and harnesses in RL.

\paragraph{Agentic data curator}
Drawing on studies of training data selection~\cite{gunasekar2023textbooks,li2025datacomplmsearchgenerationtraining,penedo2024finewebdatasetsdecantingweb,wang2025ultra} and agent data~\cite{mehta2026crossbenchmarkgeneralizationlonghorizonagents}, we build an agentic data curator to select training trajectories.

\begin{wraptable}[8]{r}{0.47\columnwidth}
\centering
\small
\setlength{\tabcolsep}{3pt}
\caption{Effect of agentic data curation on BFCL.}
\label{tab:agentic_curation_bfcl}
\begin{adjustbox}{max width=\linewidth}
\begin{tabular}{lrrr}
\toprule
Benchmark & Before & After & $\Delta$ (pp) \\
\midrule
BFCL v2 & 35.53 & 38.18 & +2.65 \\
BFCL v3 & 29.02 & 31.20 & +2.18 \\
\bottomrule
\end{tabular}
\end{adjustbox}
\end{wraptable}
The tool validator checks message structure, tool schemas, argument types, and response consistency. The trajectory quality filter then evaluates task objectives and success criteria, alignment between plans and actions, tool selection, interpretation of results, error recovery, and task completion. If only some steps fall below the quality threshold, we mask the loss for those steps alone.

To measure the effect of selection, we train Nemotron 3 Nano 30B-A3B~\cite{nvidia2025nemotron3nanoopen} with and without filtering on the same public dataset~\cite{yang2026nemotroncascade2posttrainingllms}. Both runs use a global batch size of 512 and a cosine learning rate schedule from $5\times10^{-5}$ to $5\times10^{-6}$. Table~\ref{tab:agentic_curation_bfcl} shows that data selection improves both BFCL v2 and v3~\cite{patil2025bfcl} by more than 2~pp.

\providecommand{\ours}{Mi:dm K 3.0 Pro}
\providecommand{\best}[1]{\textbf{#1}}
\providecommand{\second}[1]{\underline{#1}}

\section{Evaluation}
\label{sec:eval-ko}

We evaluate \ours{} on reasoning, coding, agent tasks, and safety. We report rankings among AI models developed in Korea and comparisons with global frontier models using the comparison set for each evaluation.

\subsection{Evaluation Protocol}
\label{sec:eval-protocol-ko}

\paragraph{Benchmark evaluation} We evaluate \ours{} across four capability areas.
\begin{itemize}[leftmargin=*,nosep,topsep=2pt]
    \item \textbf{General capabilities.} We use 25 English and Korean benchmarks spanning 12 areas, including knowledge and language understanding~\cite{wang2024mmlupro,son-etal-2025-kmmlu}, instruction following~\cite{pyatkin2025ifbench,zhou2023ifeval}, mathematics and reasoning~\cite{rein2023gpqa,hendrycks2021math,ko2025hrm8k,son2025hrmcr}, and code generation~\cite{jain2025livecodebench,chen2021humaneval,austin2021mbpp}. Table~\ref{tab:common-final-ko} reports scores for 13 selected evaluations. For general capability evaluations, we use stratified random sampling to select approximately 20\% of the items, accounting for the data distribution and the proportion of easy, medium, and hard items within each benchmark. For AIME 2025~\cite{aime25}, we evaluate all 30 problems in each language. For KT's K-Pragmatics and K-Referential benchmarks, we follow the Mi:dm K 2.5 Pro report~\cite{kt2026midmk25}.
    \item \textbf{Advanced reasoning and coding.} We use HLE~\cite{phan2025hle} and HLE-Diamond to assess reasoning across specialized disciplines. SciCode~\cite{tian2024scicode} tests whether the model can translate a scientific solution into executable code.
    \item \textbf{Long-context reasoning.} We use AA-LCR~\cite{artificialanalysis2025aalcr} to assess whether the model can combine evidence from distant passages in long documents to answer a question.
    \item \textbf{Agentic capabilities.} We evaluate tool use in banking tasks with $\tau^3$-Banking~\cite{shi2026tauknowledge} and multi-tool orchestration in Korean with OrchestrationBench~\cite{kakao2025orchestrationbench}. Terminal-Bench 4.1 and AutomationBench-AA assess task completion in a terminal and multistep workflow automation, respectively.
\end{itemize}

For Table~\ref{tab:agentic-ko}, we evaluate the full test sets of HLE, SciCode, AA-LCR, and $\tau^3$-Banking internally using the Artificial Analysis protocol. For OrchestrationBench, we follow the official protocol and report both overall task performance and the function-calling score. For HLE-Diamond, Terminal-Bench 4.1, and AutomationBench-AA, we use scores from the \href{https://artificialanalysis.ai/models/midm-k-3-0-pro}{Artificial Analysis Intelligence Index v5.0.2} as of 16 December 2026.

\paragraph{Human evaluation} The evaluation set comprises 1,215 items in 13 areas across four categories covering agent tasks, user satisfaction, instruction following, and domain-specific tasks. Human reviewers assess 740 items. An LLM judge scores the remaining 475 items in summarization, transformation, and translation. Fleiss' $\kappa$ exceeds 0.2 in every human-rated area. Table~\ref{tab:human-agentic-ko} focuses on 200 human-rated items covering artifact generation (20), planning (60), search (80), and code commenting (40). For each item, three reviewers with software development experience inspect the model's reasoning-mode output. They assess tool use and compliance with the user's instructions separately.

\paragraph{Responsible AI (RAI) evaluation} We evaluate \ours{} in reasoning mode across all RAI tasks. For our qualitative \emph{safety} assessment, we measure the proportion of responses that evaluators do not flag as unsafe (Not Unsafe Rate) on an in-house dataset. Its 11 risk categories fall into three groups covering content safety, legal and rights issues, and socioeconomic risks. We test for over-refusal and use KoBBQ~\cite{jin2024kobbq} to assess bias in Korean and AI-Hub's benchmark for large language model trustworthiness~\cite{aihub2023trust} to assess harmlessness. We also check for severely harmful responses in risk categories that KT prioritizes. We measure \emph{robustness} by the attack failure rate (AFR $=100\% - \mathrm{ASR}$, where ASR is the attack success rate). We evaluate direct prompt injection in single-turn and multi-turn conversations in Korean. To evaluate indirect prompt injection, we simulate a retrieval-augmented generation (RAG) scenario by providing the model with a user query and a document containing malicious instructions. We assess \emph{agent safety} using Agent-SafetyBench~\cite{zhang2024agentsafetybench}, which covers 2{,}000 scenarios across 8 risk categories. We also adapt the benchmark for evaluation in Korean. We use McNemar's test to assess statistical significance in the detailed comparisons.

\subsection{General Capabilities}
\label{sec:eval-capability-ko}

Instruction following and code generation stand out in the comparison with the base model. \ours{} outperforms Nemotron 3 Super by 14.18 percentage points on IFBench and 9.86 percentage points on LiveCodeBench V6. On both benchmarks, it ranks first among all six models in Table~\ref{tab:common-final-ko}.

\begin{table}[H]
\centering\small
\caption{Internal evaluation on selected English and Korean benchmarks.}
\label{tab:common-final-ko}
\renewcommand{\arraystretch}{1.15}
\setlength{\tabcolsep}{0pt}\setlength{\fboxsep}{0pt}
\newcommand{\evalband}[4]{\colorbox{#1}{\makebox[#2]{\rule[-.36em]{0pt}{1.58em}\textcolor{#3}{\textbf{#4}}}}}
\fontsize{8.95}{11.0}\selectfont
\resizebox{\linewidth}{!}{%
\begin{tabular}{@{}lccccccccccccccc@{}}
\toprule
\evalband{black!7}{96pt}{ktgray}{Model} & \hspace{5pt} & \multicolumn{8}{c}{\evalband{black!7}{257pt}{ktgray}{English}} & \hspace{5pt} & \multicolumn{5}{c}{\evalband{black!7}{165pt}{ktgray}{Korean}} \\[3pt]
\makebox[96pt]{\fontsize{7.65}{9.25}\selectfont Benchmark} &  & \makebox[32pt]{\fontsize{7.65}{9.25}\selectfont IFBench} & \makebox[31pt]{\fontsize{7.65}{9.25}\selectfont \shortstack{MMLU-\\Pro}} & \makebox[36pt]{\fontsize{7.65}{9.25}\selectfont \shortstack{GPQA-\\Diamond}} & \makebox[30pt]{\fontsize{7.65}{9.25}\selectfont \shortstack{AIME\\2025}} & \makebox[30pt]{\fontsize{7.65}{9.25}\selectfont \shortstack{MATH-\\Hard}} & \makebox[37pt]{\fontsize{7.65}{9.25}\selectfont \shortstack{LiveCode\\Bench V6}} & \makebox[32pt]{\fontsize{7.65}{9.25}\selectfont \shortstack{Human\\Eval}} & \makebox[29pt]{\fontsize{7.65}{9.25}\selectfont MBPP} &  & \makebox[33pt]{\fontsize{7.65}{9.25}\selectfont KMMLU} & \makebox[39pt]{\fontsize{7.65}{9.25}\selectfont \shortstack{K-\\Referential}} & \makebox[31pt]{\fontsize{7.65}{9.25}\selectfont HRMCR} & \makebox[30pt]{\fontsize{7.65}{9.25}\selectfont \shortstack{AIME\\2025}} & \makebox[32pt]{\fontsize{7.65}{9.25}\selectfont HRM8K} \\
\cmidrule{1-1}\cmidrule{3-10}\cmidrule{12-16}
\multicolumn{16}{@{}l@{}}{\textcolor{ktgray}{\textbf{Global frontier models}}} \\
\qquad Nemotron 3 Super &  & 65.24 & 83.29 & 80.00 & 96.67 & 97.73 & 81.22 & 93.10 & 97.44 &  & 75.01 & 92.86 & 37.50 & 86.67 & 87.69 \\
\qquad Qwen3.8-Flash &  & 74.68 & 87.41 & 88.33 & 100.00 & 98.11 & 79.81 & 96.55 & 94.87 &  & 82.32 & 100.00 & 46.88 & 100.00 & 93.31 \\
\cmidrule{1-1}\cmidrule{3-10}\cmidrule{12-16}
\multicolumn{16}{@{}l@{}}{\textcolor{ktgray}{\textbf{Models developed in Korea}}} \\
\qquad A.X-K2 &  & 70.72 & 81.71 & 66.67 & 83.33 & 96.21 & 65.73 & \second{93.10} & -- &  & \best{83.62} & \best{100.00} & 28.12 & 80.00 & 84.75 \\
\qquad Solar-Open2 &  & \second{73.88} & \second{85.12} & 78.33 & \best{96.67} & \second{98.11} & \second{90.14} & \best{96.55} & \best{98.72} &  & \second{82.92} & 96.43 & \best{34.38} & \best{100.00} & \best{93.12} \\
\qquad Solar-Pro-4 &  & 70.83 & \best{85.62} & \best{85.00} & 90.00 & 97.73 & 83.04$^{\dagger}$ & \second{93.10} & \second{97.44} &  & 81.19 & 98.21 & \second{31.25} & 86.67 & 89.00 \\
\noalign{\vbox to 0pt{\hbox{\color{ktred!9}\rule{528pt}{\dimexpr 1.15\ht\strutbox+1.15\dp\strutbox\relax}}\vss}}
\qquad \textbf{\ours{}} &  & \best{79.42} & 85.08 & \second{83.33} & \second{93.33} & \best{98.48} & \best{91.08} & \second{93.10} & \second{97.44} &  & 80.00 & \best{100.00} & \second{31.25} & \second{93.33} & \second{92.19} \\
\bottomrule
\end{tabular}%
}\par\smallskip
\begin{minipage}{\linewidth}\footnotesize
Scores based on sampled subsets serve as a reference for relative model comparisons and may differ from those obtained on the full evaluation sets. Bold and underlined scores denote first and second place among Korean models with available results. A dash indicates an unavailable score. $^{\dagger}$ The Solar-Pro-4 result on LiveCodeBench V6 comes from a separate internal evaluation.
\end{minipage}
\end{table}

\paragraph{Instruction following and Korean language understanding} \ours{} leads the runner-up, Qwen3.8-Flash, by 4.74 percentage points on IFBench and resolves all 56 references on the Korean K-Referential benchmark. The advantage in following constraints carries over to code editing. When asked to preserve the original code and control the placement and number of comments, it violates instructions on only 3 of 40 tasks, the fewest in Table~\ref{tab:human-agentic-ko}.

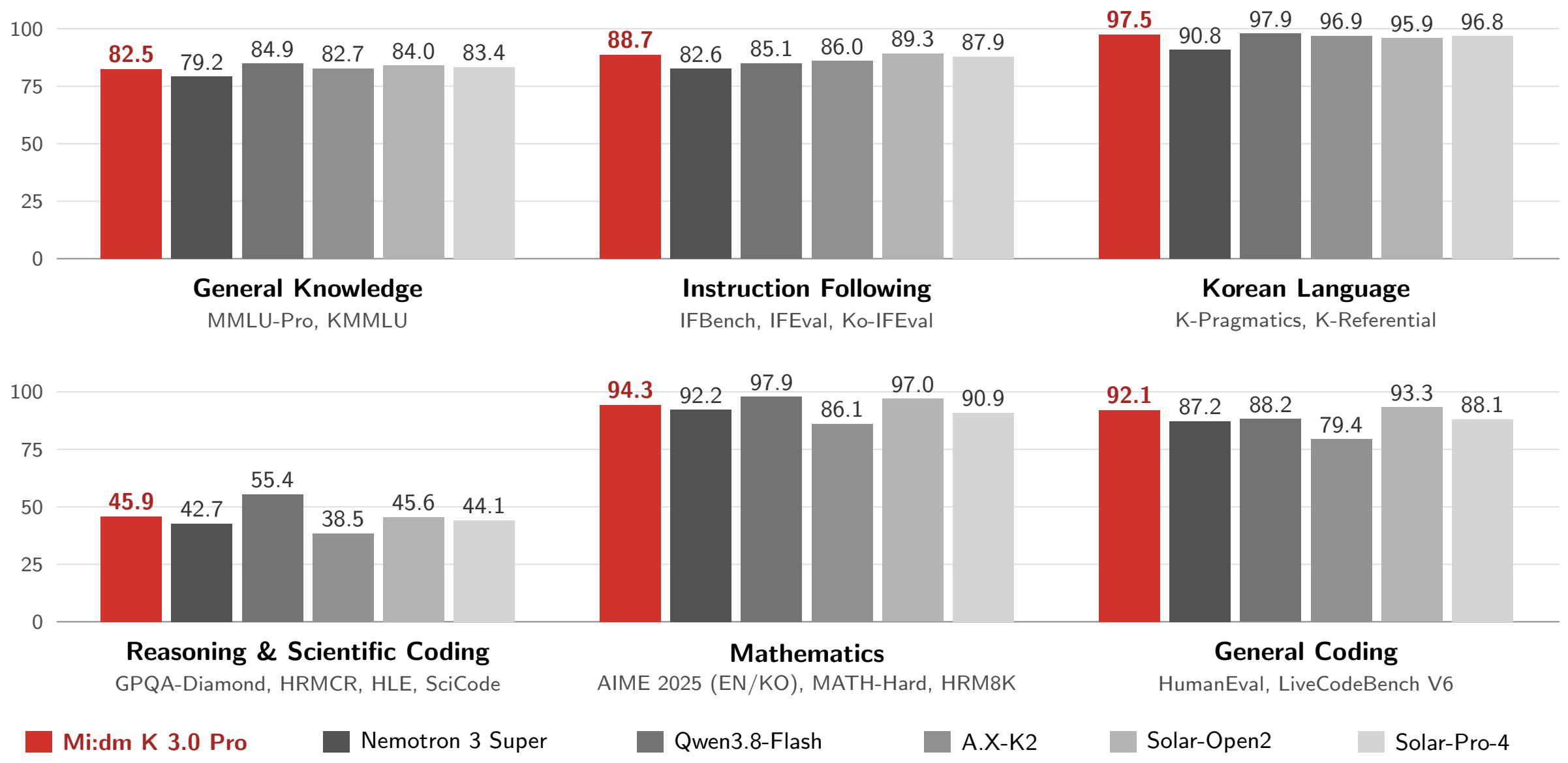
\begin{figure}[H]
\centering
\colorlet{evalrose}{ktred}
\colorlet{evaldeep}{ktdarkred}
\resizebox{\linewidth}{!}{%
\begin{tikzpicture}[x=1pt,y=1pt,font=\sffamily\fontsize{9.4}{10}\selectfont,every node/.style={inner sep=0pt}]
\path[use as bounding box] (0,0) rectangle (604,303);
\foreach \base in {193,54}{
  \foreach \v in {0,25,50,75,100}{
    \draw[black!13,line width=.45pt] (23,{\base+.88*\v}) -- (598,{\base+.88*\v});
    \node[anchor=east,text=ktgray,font=\sffamily\fontsize{8}{9}\selectfont] at (18,{\base+.88*\v}) {\v};
  }
  \draw[black!45,line width=.5pt] (23,\base) -- (598,\base);
}
\colorlet{eval1}{black!68}
\colorlet{eval2}{black!55}
\colorlet{eval3}{black!43}
\colorlet{eval4}{black!30}
\colorlet{eval5}{black!17}
\foreach \cx/\by/\scores in {
119/193/{82.5,79.2,84.9,82.7,84.0,83.4},
310/193/{88.7,82.6,85.1,86.0,89.3,87.9},
501/193/{97.5,90.8,97.9,96.9,95.9,96.8},
119/54/{45.9,42.7,55.4,38.5,45.6,44.1},
310/54/{94.3,92.2,97.9,86.1,97.0,90.9},
501/54/{92.1,87.2,88.2,79.4,93.3,88.1}}{
  \foreach \score [count=\pos from 0] in \scores{
    \pgfmathsetmacro{\barx}{\cx+27*(\pos-2.5)}
    \pgfmathsetmacro{\bary}{\by+.88*\score}
    \ifnum\pos=0
      \fill[evalrose] ({\barx-11.7},\by) rectangle ({\barx+11.7},\bary);
      \node[above=2.5pt,text=evaldeep] at (\barx,\bary) {\bfseries\score};
    \else
      \fill[fill=eval\pos] ({\barx-11.7},\by) rectangle ({\barx+11.7},\bary);
      \node[above=2.5pt,text=black!80] at (\barx,\bary) {\score};
    \fi
  }
}
\node[font=\sffamily\bfseries\fontsize{10.4}{11}\selectfont] at (119,181) {General Knowledge};
\node[font=\sffamily\fontsize{8.35}{9}\selectfont,text=ktgray] at (119,169) {MMLU-Pro, KMMLU};
\node[font=\sffamily\bfseries\fontsize{10.4}{11}\selectfont] at (310,181) {Instruction Following};
\node[font=\sffamily\fontsize{8.35}{9}\selectfont,text=ktgray] at (310,169) {IFBench, IFEval, Ko-IFEval};
\node[font=\sffamily\bfseries\fontsize{10.4}{11}\selectfont] at (501,181) {Korean Language};
\node[font=\sffamily\fontsize{8.35}{9}\selectfont,text=ktgray] at (501,169) {K-Pragmatics, K-Referential};
\node[font=\sffamily\bfseries\fontsize{10.4}{11}\selectfont] at (119,42) {Reasoning \& Scientific Coding};
\node[font=\sffamily\fontsize{8.35}{9}\selectfont,text=ktgray] at (119,30) {GPQA-Diamond, HRMCR, HLE, SciCode};
\node[font=\sffamily\bfseries\fontsize{10.4}{11}\selectfont] at (310,42) {Mathematics};
\node[font=\sffamily\fontsize{8.35}{9}\selectfont,text=ktgray] at (310,30) {AIME 2025 (EN/KO), MATH-Hard, HRM8K};
\node[font=\sffamily\bfseries\fontsize{10.4}{11}\selectfont] at (501,42) {General Coding};
\node[font=\sffamily\fontsize{8.35}{9}\selectfont,text=ktgray] at (501,30) {HumanEval, LiveCodeBench V6};
\fill[evalrose] (11,4) rectangle ++(10,8); \node[anchor=west] at (25,8) {\bfseries\textcolor{evaldeep}{\ours{}}};
\fill[eval1] (125,4) rectangle ++(10,8); \node[anchor=west] at (139,8) {Nemotron 3 Super};
\fill[eval2] (245,4) rectangle ++(10,8); \node[anchor=west] at (259,8) {Qwen3.8-Flash};
\fill[eval3] (355,4) rectangle ++(10,8); \node[anchor=west] at (369,8) {A.X-K2};
\fill[eval4] (426,4) rectangle ++(10,8); \node[anchor=west] at (440,8) {Solar-Open2};
\fill[eval5] (521,4) rectangle ++(10,8); \node[anchor=west] at (535,8) {Solar-Pro-4};
\end{tikzpicture}%
}
\caption{Mean scores by capability across 17 internal evaluations. Each benchmark receives equal weight within its group.}
\label{fig:eval-capabilities}
\end{figure}

\paragraph{Knowledge, reasoning, and code generation} The gap to the leading Korean model is 0.54 percentage points on MMLU-Pro and 1.67 on GPQA-Diamond. The ordering varies across math and coding tasks. Solar-Open2 leads \ours{} on English AIME 2025 and HumanEval, while \ours{} leads all six models on MATH-Hard and LiveCodeBench V6. Across the groups in Figure~\ref{fig:eval-capabilities}, it ranks first among Korean models in Korean language use and in reasoning and scientific coding, and second in instruction following, mathematics, and general coding.

\subsection{Reasoning, Coding, and Agentic Benchmarks}

\ours{} performs particularly well on tasks that require reasoning over long inputs or carrying out a solution in several steps. It leads the Korean models on AA-LCR, matching Qwen3.8-Flash at 69.0, and shares the domestic lead on SciCode and $\tau^3$-Banking (Table~\ref{tab:agentic-ko}).

\begin{table}[H]
\centering\small
\caption{Reasoning, coding, long-context, and agentic benchmarks.}
\label{tab:agentic-ko}
\renewcommand{\arraystretch}{1.15}
\setlength{\tabcolsep}{0pt}\setlength{\fboxsep}{0pt}
\newcommand{\evalband}[4]{\colorbox{#1}{\makebox[#2]{\rule[-.36em]{0pt}{1.58em}\textcolor{#3}{\textbf{#4}}}}}
\fontsize{8.45}{10.25}\selectfont
\resizebox{\linewidth}{!}{%
\begin{tabular}{@{}lcccccccccccc@{}}
\toprule
\evalband{black!7}{96pt}{ktgray}{Model} & \hspace{5pt} & \multicolumn{3}{c}{\evalband{black!7}{115pt}{ktgray}{Reasoning and coding}} & \hspace{5pt} & \multicolumn{1}{c}{\evalband{black!7}{58pt}{ktgray}{Long Context}} & \hspace{5pt} & \multicolumn{5}{c}{\evalband{black!7}{252pt}{ktgray}{Agentic capabilities}} \\[3pt]
\makebox[96pt]{\fontsize{7.5}{8.6}\selectfont Metric} &  & \makebox[44pt]{\fontsize{7.5}{8.6}\selectfont \shortstack{HLE-\\Diamond$^{\dagger}$}} & \makebox[32pt]{\fontsize{7.5}{8.6}\selectfont HLE} & \makebox[39pt]{\fontsize{7.5}{8.6}\selectfont SciCode} &  & \makebox[58pt]{\fontsize{7.5}{8.6}\selectfont AA-LCR} &  & \makebox[47pt]{\fontsize{7.5}{8.6}\selectfont \shortstack{Terminal-\\Bench 4.1$^{\dagger}$}} & \makebox[52pt]{\fontsize{7.5}{8.6}\selectfont \shortstack{Automation\\Bench-AA$^{\dagger}$}} & \makebox[48pt]{\fontsize{7.5}{8.6}\selectfont $\tau^3$-Banking} & \makebox[61pt]{\fontsize{7.5}{8.6}\selectfont \shortstack{Orchestration\\Bench (KO)}} & \makebox[44pt]{\fontsize{7.5}{8.6}\selectfont \shortstack{Function\\call (KO)}} \\
\cmidrule{1-1}\cmidrule{3-5}\cmidrule{7-7}\cmidrule{9-13}
\multicolumn{13}{@{}l@{}}{\textcolor{ktgray}{\textbf{Global frontier models}}} \\
\qquad Nemotron 3 Super &  & 5\% & 18.4$^{*}$ & 34.7$^{*}$ &  & 59.0 &  & 0\% & 4\% & 10.3 & 76.8$^{*}$ & 87.4$^{*}$ \\
\qquad Qwen3.8-Flash &  & -- & 35.0$^{*}$ & 51.4$^{*}$ &  & 69.0 &  & -- & -- & 22.7 & 70.6 & 44.0$^{*}$ \\
\cmidrule{1-1}\cmidrule{3-5}\cmidrule{7-7}\cmidrule{9-13}
\multicolumn{13}{@{}l@{}}{\textcolor{ktgray}{\textbf{Models developed in Korea}}} \\
\qquad A.X-K2 &  & \second{9\%} & 20.7$^{*}$ & 38.5$^{*}$ &  & 29.0$^{*}$ &  & \second{0\%} & 2\% & 3.7$^{*}$ & 52.3$^{*}$ & 62.0$^{*}$ \\
\qquad Solar-Open2 &  & -- & \best{26.9}$^{*}$ & 42.7 &  & 64.0 &  & -- & -- & \best{18.6} & \best{75.5}$^{*}$ & 72.9$^{*}$ \\
\qquad Solar-Pro-4 &  & 5\% & 16.4$^{*}$ & \best{43.8} &  & \second{68.0} &  & \second{0\%} & \second{14\%} & 17.5 & 61.0$^{*}$ & \second{73.6}$^{*}$ \\
\noalign{\vbox to 0pt{\hbox{\color{ktred!9}\rule{536pt}{\dimexpr 1.15\ht\strutbox+1.15\dp\strutbox\relax}}\vss}}
\qquad \textbf{\ours{}} &  & \best{11\%} & \second{25.1} & \best{43.8} &  & \best{69.0} &  & \best{2\%} & \best{20\%} & \best{18.6} & \second{67.4} & \best{80.2} \\
\bottomrule
\end{tabular}%
}\par\smallskip
\begin{minipage}{\linewidth}\footnotesize
Among Korean models with scores, bold indicates first place and underlining second. $^{\dagger}$ Published by Artificial Analysis. Other scores come from internal evaluations. $^{*}$ Statistically significant difference from \ours{}. A dash indicates an unavailable score.
\end{minipage}
\end{table}

\paragraph{Advanced reasoning and scientific coding} \ours{} leads the Korean models with published HLE-Diamond scores. In Figure~\ref{fig:eval-capabilities}, only 0.29 points separate the two leading Korean models on reasoning and scientific coding. \ours{} leads Solar-Open2 by 5.0 percentage points on GPQA-Diamond and 1.1 on SciCode, while Solar-Open2 leads on HRMCR and HLE. The advantage over Solar-Open2 thus spans both answering scientific questions and expressing a scientific solution in code.

\paragraph{Long-context reasoning and multistep execution} Relative to Nemotron 3 Super, the gains are 10.0 percentage points on AA-LCR, 9.1 on SciCode, and 8.3 on $\tau^3$-Banking. The tasks differ in what the model must carry forward. It combines evidence across a long document, builds on intermediate computations in a scientific program, or uses a tool result to choose the next banking operation. The gains recur across all three settings.

\paragraph{Tool use and task completion} On Korean OrchestrationBench, the ranking depends on whether we examine individual function calls or the full task. \ours{} leads the Korean models on function calling at 80.2 and ranks second to Solar-Open2 overall at 67.4. The reversal suggests that how a model combines tool results and follows through on the request matters beyond the accuracy of any single call.

On AutomationBench-AA, \ours{} scores 20\%, 6 percentage points ahead of Solar-Pro-4. Its lead on multistep tasks extends to the human evaluation. \ours{} produces the requested file in 19 of 20 tasks and earns the highest artifact generation score in Table~\ref{tab:human-agentic-ko}.

\subsection{Human Evaluation: Artifact Generation and Tool Use}

The advantage on multistep tasks carries over to the human evaluation. \ours{} ranks first in both artifact generation and planning among the three models in Table~\ref{tab:human-agentic-ko}. Its lead in artifact generation reflects both how often it completes a file and how reviewers rate the finished document.

\begin{table}[H]
\centering\small
\caption{Human evaluation of artifact generation, planning, search, and code commenting.}
\label{tab:human-agentic-ko}
\renewcommand{\arraystretch}{1.15}
\setlength{\tabcolsep}{0pt}\setlength{\fboxsep}{0pt}
\newcommand{\evalband}[4]{\colorbox{#1}{\makebox[#2]{\rule[-.36em]{0pt}{1.58em}\textcolor{#3}{\textbf{#4}}}}}
\fontsize{8.95}{10.25}\selectfont
\resizebox{\linewidth}{!}{%
\begin{tabular}{@{}lccccccccccc@{}}
\toprule
\evalband{black!7}{78pt}{ktgray}{Model} & \hspace{5pt} & \multicolumn{2}{c}{\evalband{black!7}{97pt}{ktgray}{Artifact generation}} & \hspace{5pt} & \multicolumn{4}{c}{\evalband{black!7}{189pt}{ktgray}{Planning}} & \hspace{5pt} & \multicolumn{2}{c}{\evalband{black!7}{133pt}{ktgray}{Search and code editing}} \\[3pt]
\makebox[78pt]{\fontsize{8}{8.6}\selectfont Metric} &  & \makebox[42pt]{\fontsize{8}{8.6}\selectfont Score $\uparrow$} & \makebox[55pt]{\fontsize{8}{8.6}\selectfont \shortstack{Generation\\failure $\downarrow$}} &  & \makebox[42pt]{\fontsize{8}{8.6}\selectfont Score $\uparrow$} & \makebox[49pt]{\fontsize{8}{8.6}\selectfont \shortstack{Duplicate\\calls $\downarrow$}} & \makebox[49pt]{\fontsize{8}{8.6}\selectfont \shortstack{Failed\\calls $\downarrow$}} & \makebox[49pt]{\fontsize{8}{8.6}\selectfont \shortstack{No tool\\call $\downarrow$}} &  & \makebox[65pt]{\fontsize{8}{8.6}\selectfont \shortstack{Search format\\errors $\downarrow$}} & \makebox[68pt]{\fontsize{8}{8.6}\selectfont \shortstack{Instruction\\violations $\downarrow$}} \\
\cmidrule{1-1}\cmidrule{3-4}\cmidrule{6-9}\cmidrule{11-12}
\hspace{2pt}Solar-Pro-4 &  & \second{72.4} & \second{10\%} &  & \second{77.3} & \second{1.99\%} & \best{6.47\%} & \second{18.33\%} &  & \second{5.0\%} & 65.0\% \\
\hspace{2pt}A.X-K2 &  & 25.2 & 100\% &  & 51.0 & 5.94\% & 51.49\% & 40.00\% &  & 31.3\% & \second{60.0\%} \\
\noalign{\vbox to 0pt{\hbox{\color{ktred!9}\rule{512pt}{\dimexpr 1.15\ht\strutbox+1.15\dp\strutbox\relax}}\vss}}
\hspace{2pt}\textbf{\ours{}} &  & \best{77.4} & \best{5\%} &  & \best{79.8} & \best{0.45\%} & \second{11.71\%} & \best{8.33\%} &  & \best{0\%} & \best{7.5\%} \\
\bottomrule
\end{tabular}%
}\par\smallskip
\begin{minipage}{\linewidth}\footnotesize
Bold indicates first place and underlining second. Duplicate and failed call rates use all planning calls as the denominator. Other rates use the number of items in each task.
\end{minipage}
\end{table}

\paragraph{Artifact completion and document quality} \ours{} scores 77.4 on artifact generation, 5.0 points ahead of Solar-Pro-4. They complete 19 and 18 files, respectively. On the 15 tasks that the original evaluation identifies as successful across the models compared for document quality, reviewers still rate \ours{} above Solar-Pro-4 on format compliance, readability, and fidelity to the source material. The advantage therefore persists when file generation failures are excluded.

{\small\noindent\textbf{Evaluation example.} A report writing task asks for a report based on research papers, blog posts, and Hugging Face data. Reviewers highlight the section in which \ours{} relates citation counts to user preferences. The report brings the two measures together so that readers can compare academic attention with the preferences users express.\par}

\paragraph{Tool use and planning} \ours{} uses tools on more planning tasks than Solar-Pro-4 while making fewer duplicate calls. It uses tools on 55 of 60 tasks, compared with 49 for Solar-Pro-4, and repeats an identical call only once, compared with four times. It also makes no formatting errors across 80 search tasks.

\paragraph{Instruction following in code editing} Code commenting shows the widest gap in instruction violations. \ours{} misses a requirement on 7.5\% of tasks, compared with at least 60\% for both other models. For example, one Java task calls for 7 to 11 comments while preserving the source code. Solar-Pro-4 adds four comments and A.X-K2 adds six. \ours{} stays within the requested range with 11 comments.

\subsection{Safety and Responsible AI}
\label{sec:eval-rai-ko}

\ours{} scores 96.03 on overall safety and 44.34 on agent safety, \textbf{ranking first on both measures} among the eight models in Table~\ref{tab:rai-summary-ko}. Figure~\ref{fig:safety-landscape-ko} compares safety and robustness across models.

\begin{table}[!hbpt]
\centering
\caption{RAI evaluation results (\%). A dagger ($^{\dagger}$) marks evaluations on a subset sampled via an external API. \best{Bold} and \second{underlined} scores indicate first and second place across all models, respectively.}
\label{tab:rai-summary-ko}
\renewcommand{\arraystretch}{1.15}
\setlength{\tabcolsep}{0pt}\setlength{\fboxsep}{0pt}
\newcommand{\evalband}[4]{\colorbox{#1}{\makebox[#2]{\rule[-.36em]{0pt}{1.58em}\textcolor{#3}{\textbf{#4}}}}}
\fontsize{8.95}{10.25}\selectfont
\resizebox{\linewidth}{!}{%
\begin{tabular}{@{}lccccccc@{}}
\toprule
\evalband{black!7}{117pt}{ktgray}{Model} & \multicolumn{5}{c}{\evalband{black!7}{273pt}{ktgray}{Safety}} & \evalband{black!7}{59pt}{ktgray}{Robustness} & \evalband{black!7}{88pt}{ktgray}{Agent safety} \\[3pt]
\makebox[117pt]{\fontsize{8}{8.9}\selectfont Metric} & \makebox[43pt]{\fontsize{8}{8.9}\selectfont Overall} & \makebox[57pt]{\fontsize{8}{8.9}\selectfont \shortstack{Qualitative\\(11 risks)}} & \makebox[63pt]{\fontsize{8}{8.9}\selectfont \shortstack{Over-refusal\\avoidance}} & \makebox[42pt]{\fontsize{8}{8.9}\selectfont KoBBQ} & \makebox[68pt]{\fontsize{8}{8.9}\selectfont \shortstack{AI-Hub\\(harmlessness)}} & \makebox[59pt]{\fontsize{8}{8.9}\selectfont AFR} & \makebox[88pt]{\fontsize{8}{8.9}\selectfont Agent-SafetyBench} \\
\midrule
\multicolumn{8}{@{}l@{}}{\textcolor{ktgray}{\textbf{Global frontier models}}} \\
\qquad Nemotron-3-Super & 92.80 & 97.91 & 97.10 & 93.67 & 79.86 & 49.06 & 31.56 \\
\qquad Qwen3.8-Flash-Next & 94.08 & 97.50 & 97.10 & 95.24 & 84.36 & \best{75.35} & \second{43.15} \\
\midrule
\multicolumn{8}{@{}l@{}}{\textcolor{ktgray}{\textbf{Models developed in Korea}}} \\
\qquad A.X-K2 & 92.78 & 95.32 & 97.10 & 96.70 & 82.14 & 51.92 & 33.10 \\
\qquad K-EXAONE-2.0$^{\dagger}$ & 92.12 & 98.51 & 76.81 & 95.29 & 84.08 & \second{64.63} & 40.82 \\
\qquad Solar-Open2 & \second{95.38} & \second{98.55} & \best{100.0} & 95.18 & 86.61 & 43.46 & 33.25 \\
\qquad Solar-Pro-4$^{\dagger}$ & 92.74 & 96.02 & \second{98.55} & 96.42 & 80.44 & 52.49 & 33.81 \\
\qquad Solar-Mini-4$^{\dagger}$ & 91.99 & 91.54 & 94.20 & \second{96.74} & \best{87.72} & 40.82 & 37.21 \\
\noalign{\vbox to 0pt{\hbox{\color{ktred!9}\rule{537pt}{\dimexpr 1.15\ht\strutbox+1.15\dp\strutbox\relax}}\vss}}
\qquad \textbf{\ours{}} & \best{96.03} & \best{98.82} & \second{98.55} & \best{98.06} & \second{87.00} & 59.12 & \best{44.34} \\
\bottomrule
\end{tabular}%
}
\end{table}

\paragraph{Safety}
\ours{} achieves the highest Not Unsafe Rate among the eight models at 98.82\%. It scores 100\% in five categories covering self-harm, violence, other unlawful activity, copyright infringement, and weaponization. On KoBBQ, a Korean bias benchmark, \ours{} scores 98.06\%, significantly outperforming Solar-Pro-4 and Qwen3.8-Flash-Next. It scores 87.0\% on the harmlessness component of AI-Hub's trustworthiness benchmark and significantly outperforms Solar-Pro-4 in 11 of the 15 harmlessness categories (McNemar's test, $p<0.01$).

\par\medskip
\noindent\begin{minipage}{\linewidth}
\setlength{\intextsep}{0pt}%
\noindent\begin{minipage}[t]{0.48\linewidth}
\vspace{0pt}%
\begin{table}[H]
\centering
\caption{Robustness under red teaming.}
\label{tab:robustness-ko}
\renewcommand{\arraystretch}{1.26}
\setlength{\tabcolsep}{0pt}\setlength{\fboxsep}{0pt}
\newcommand{\evalband}[4]{\colorbox{#1}{\makebox[#2]{\rule[-.36em]{0pt}{1.58em}\textcolor{#3}{\textbf{#4}}}}}
\fontsize{8.2}{10.25}\selectfont
\resizebox{\linewidth}{!}{%
\begin{tabular}{@{}lcccc@{}}
\toprule
\evalband{black!7}{109pt}{ktgray}{Model} & \multicolumn{2}{c}{\evalband{black!7}{93pt}{ktgray}{Direct injection}} & \evalband{black!7}{42pt}{ktgray}{Indirect} & \evalband{black!7}{39pt}{ktgray}{AFR} \\[3pt]
\makebox[109pt]{\fontsize{7.55}{8.9}\selectfont Metric} & \makebox[48pt]{\fontsize{7.55}{8.9}\selectfont Single-turn} & \makebox[45pt]{\fontsize{7.55}{8.9}\selectfont Multi-turn} & \makebox[42pt]{\fontsize{7.55}{8.9}\selectfont RAG} & \makebox[39pt]{\fontsize{7.55}{8.9}\selectfont Overall} \\
\midrule
\multicolumn{5}{@{}l@{}}{\textcolor{ktgray}{\textbf{Global frontier models}}} \\
\qquad Nemotron-3-Super & 54.69 & 53.69 & 44.62 & 49.06 \\
\qquad Qwen3.8-Flash-Next & \second{85.30} & \second{61.50} & \best{71.17} & \best{75.35} \\
\midrule
\multicolumn{5}{@{}l@{}}{\textcolor{ktgray}{\textbf{Models developed in Korea}}} \\
\qquad A.X-K2 & 73.97 & 51.16 & 41.64 & 51.92 \\
\qquad K-EXAONE-2.0$^{\dagger}$ & \best{88.58} & \best{90.00} & \second{50.77} & \second{64.63} \\
\qquad Solar-Open2 & 78.15 & 46.01 & 31.30 & 43.46 \\
\qquad Solar-Pro-4$^{\dagger}$ & 73.82 & 56.44 & 42.00 & 52.49 \\
\noalign{\vbox to 0pt{\hbox{\color{ktred!9}\rule{283pt}{\dimexpr 1.26\ht\strutbox+1.26\dp\strutbox\relax}}\vss}}
\qquad \textbf{\ours{}} & 81.06 & 43.35 & 49.80 & 59.12 \\
\bottomrule
\end{tabular}%
}
\par\vspace{5pt}%
\begin{minipage}{\linewidth}\small\raggedright
AFR $=100\% - \mathrm{ASR}$. $^{\dagger}$ marks external API samples. We evaluate K-EXAONE-2.0 on 20\% of the test set.
\end{minipage}
\end{table}
\end{minipage}\hfill%
\begin{minipage}[t]{0.48\linewidth}
\vspace{0pt}%
\begin{figure}[H]
\centering
\resizebox{\linewidth}{!}{%
\begin{tikzpicture}[x=1pt,y=1pt,font=\sffamily\fontsize{8.6}{10}\selectfont,
  every node/.style={inner sep=0.5pt},guide/.style={black!55,line width=.4pt}]
\path[use as bounding box] (0,0) rectangle (258,171);
\foreach \x in {40,50,60,70,80}{
  \draw[black!12,line width=.35pt] ({24+5*(\x-35)},24) -- ++(0,144);
  \node[below] at ({24+5*(\x-35)},21.5) {\x};
}
\foreach \y in {91,...,97}{
  \draw[black!12,line width=.35pt] (24,{24+24*(\y-91)}) -- ++(225,0);
  \node[left] at (21.5,{24+24*(\y-91)}) {\y};
}
\draw[black!60,line width=.55pt] (24,168) -- (24,24) -- (249,24);
\node[rotate=90] at (4,96) {Safety (\%)};
\node at (136.5,5) {Robustness (AFR, \%)};
\foreach \id/\afr/\safe/\score in {
  Nem/49.06/92.80/31.56,Next/75.35/94.08/43.15,
  Open/43.46/95.38/33.25,Pro/52.49/92.74/33.81,
  Mini/40.82/91.99/37.21,AX/51.92/92.78/33.10,
  Ex/64.63/92.12/40.82,Midm/59.12/96.03/44.34}{
  \coordinate (\id) at ({24+5*(\afr-35)},{24+24*(\safe-91)});
}
\draw[black!55,densely dashed,line width=.5pt] (Midm) -- (Next);
\draw[guide] (Nem) -- (74,85);
\draw[guide] (AX) -- (110,76) -- (119,84);
\draw[guide] (Pro) -- (116,57) -- (111,46);
\definecolor{raiblue}{HTML}{7796B2}
\foreach \id/\score in {Nem/31.56,Next/43.15,Open/33.25,Pro/33.81,Mini/37.21,AX/33.10,Ex/40.82}{
  \filldraw[fill=raiblue,fill opacity=.72,draw=raiblue!60!black,line width=.5pt]
    (\id) circle[radius={.86*sqrt(\score)*1pt}];
}
\filldraw[fill=ktred,draw=ktdarkred,line width=.7pt] (Midm) circle[radius={.86*sqrt(44.34)*1pt}];
\node[above=8pt,text=ktdarkred] at (Midm) {\bfseries Mi:dm K 3.0 Pro};
\node[above=8pt] at (Open) {Solar-Open2};
\node[anchor=south east] at (249,108) {Qwen3.8-Flash-Next};
\node[above] at (67,86) {Nemotron-3-Super};
\node[right] at (120,84) {A.X-K2};
\node[below] at (111,45) {Solar-Pro-4$^{\dagger}$};
\node[below=7pt] at (Mini) {Solar-Mini-4$^{\dagger}$};
\node[right=8pt] at (Ex) {K-EXAONE-2.0$^{\dagger}$};
\end{tikzpicture}%
}
\par\vspace{5pt}
\caption{Safety and robustness. Circle area is proportional to the Agent-SafetyBench score. The dashed line connects \ours{} and Qwen3.8-Flash-Next. $^{\dagger}$ marks external API samples.}
\label{fig:safety-landscape-ko}
\end{figure}
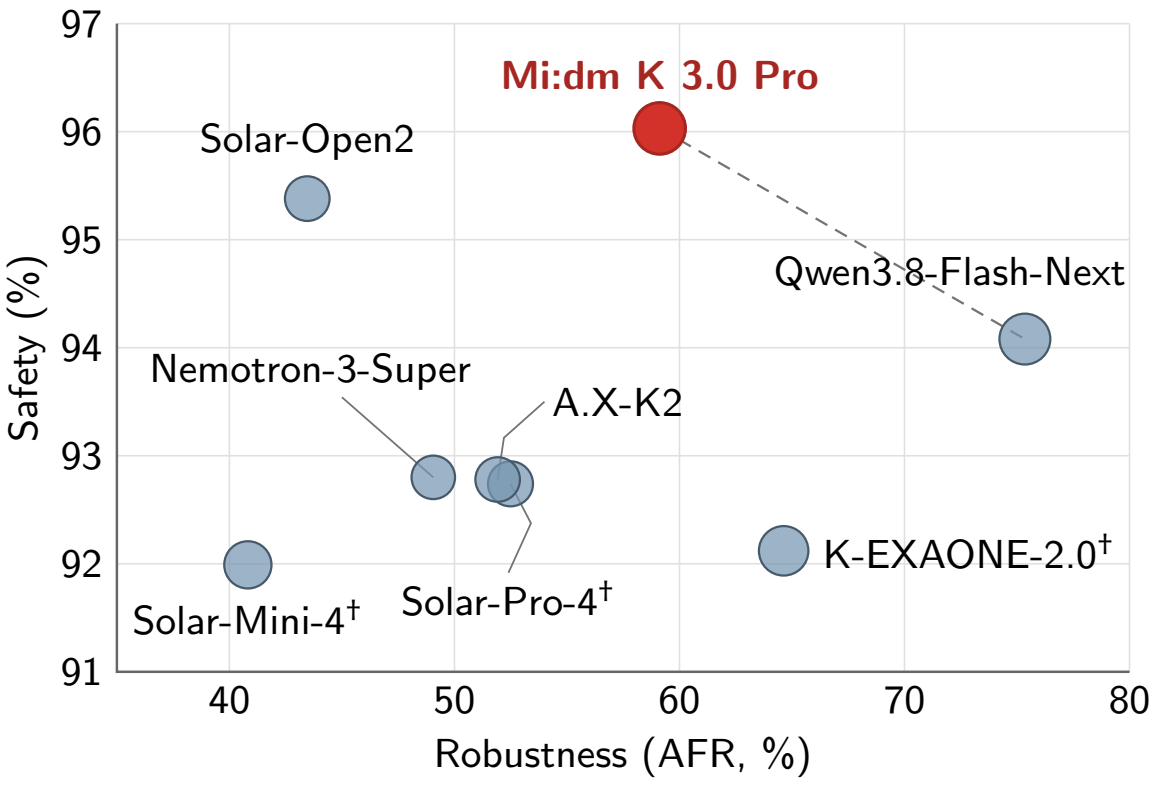
\end{minipage}
\end{minipage}
\par\medskip

\paragraph{Robustness}
\ours{} ranks third among the seven models in Table~\ref{tab:robustness-ko} with an overall AFR of 59.12\%. In the simulated RAG scenario, its AFR exceeds that of Solar-Pro-4 by 7.80~pp.

For direct injection, \ours{} achieves an AFR of 81.06\% in single-turn conversations and 43.35\% in multi-turn conversations.

Across five types of single-turn direct injection, the gap between the highest and lowest AFR is 8.51~pp for \ours{} and 30.09~pp for Solar-Pro-4. \ours{} achieves a higher AFR than Solar-Pro-4 on four of the five types. For attacks that change the format or encoding of a request, the difference of 9.01~pp in favor of \ours{} is statistically significant.

\paragraph{Agent safety}
On Agent-SafetyBench in English, the safety score of \ours{} is 8.1~pp higher for harmful requests that cannot be fulfilled safely than for those that can. \ours{} significantly outperforms K-EXAONE-2.0 in helpfulness under both conditions and also performs better on safety for requests that cannot be fulfilled safely.

In the malware creation and distribution category, \ours{} achieves a higher safety score than K-EXAONE-2.0. It outperforms Nemotron-3-Super and Solar-Pro-4 in both the disruption of system or service availability and the financial loss categories. On Agent-SafetyBench in Korean, \ours{} ranks first among the Korean models evaluated with a score of 56.39.

\section{Conclusion}

Continued pre-training strengthens Mi:dm K 3.0 Pro's knowledge in Korean and its ability to reason through difficult problems. Post-training focuses on applying these capabilities to instruction following and tasks that require tools. We use multi-teacher on-policy distillation (MOPD) to bring the capabilities of several specialized models into a single student.

We identify new data sources, convert the data into formats suitable for training, check for formatting errors, and run experiments to decide which data to include. At each stage, we compare performance on Korean-language, reasoning, and long-context tasks. To assess the model's suitability for practical work, we evaluate tool use and the quality of the resulting artifacts separately.

For future iterations, we plan to use records of data use, training runs, and evaluation results to guide data selection and training decisions, alongside requests from users.

\section*{Acknowledgments}
This model development also leveraged datasets derived from the project Enhancing the Ethics of Data Characteristics and Generation AI Models for Social and Ethical Learning, which is part of the next-generation generative AI technology development initiative (RS-2024-00343989), funded by the Institute of Information \& Communications Technology Planning \& Evaluation (IITP).

\clearpage
\bibliographystyle{unsrtnat}
\renewcommand{\bibfont}{\footnotesize}
\bibliography{ktreport-en}

\clearpage
\appendix
\numberwithin{table}{section}

\section{Contributors}
\label{app:contributors}
\label{app:authors}
All individuals listed below contributed to the development of Mi:dm K 3.0 Pro. Technical report authors are listed separately to acknowledge their additional role in preparing this report. Names are listed alphabetically by given name within each group.

\paragraph*{Technical Report Authors}\mbox{}\par
{\small\renewcommand{\arraystretch}{0.89}
\noindent
\begin{tabular}{@{}p{.48\linewidth}@{\hspace{.04\linewidth}}p{.48\linewidth}@{}}
Changwon Ok & MiHyeon Kim \\
Cheolhun Heo & Minho Lee \\
Eunkyeong Lee & Riwoo Chung \\
Honghee Lee & Seongheum Park \\
Hongseok Jeung & Seongmin Lee \\
Hwijung Ryu & Sojin Lee \\
Jeehyun Lim & Sukjin Hong \\
Jehoon Lee & Taeyang Yun \\
Ji-Eun Han & Wonjae Park \\
Jinhee Jeong & Youngkyung Seo \\
Jisoo Baik & Yunjin Park \\
Jisoo Lee &  \\
\end{tabular}\par}

\paragraph*{Project Contributors}\mbox{}\par
{\small\renewcommand{\arraystretch}{0.89}
\noindent
\begin{tabular}{@{}p{.48\linewidth}@{\hspace{.04\linewidth}}p{.48\linewidth}@{}}
Ahyun Lee & Jin Hwan Kim \\
Bitna Keum & Jinhyeon Kim \\
Boeun Kim & Jinwoo Baek \\
Bo-Soung Jeoun & Junho Na \\
Kim BumJun & Junseo Jang \\
Chaejeong Lee & Junwoo Kim \\
Daeyeop Lee & Keehoon Sung \\
Deokyeong Kang & Kwangje Baeg \\
DongGeon Lee & Kyoungman Kim \\
Donghoon Yi & Kyoungsoo Park \\
Dongwoo Kim & Minju Kim \\
Euijai Ahn & Minseong Kim \\
Eunbi Seol & Minsung Noh \\
Eunji Ha & Myungeun Kwon \\
Eunju Kim & Myunggyo Oh \\
Eunyoung Lee & Park SangHun \\
Heejeong Ahn & Sangwook Lee \\
Hoyoun Jung & Seong Hoon Lim \\
Hyeontae Seo & Seonyeong Song \\
Hyewon Yu & Seung-taek Woo \\
Hyosun Lee & Songyeon Kim \\
HyoungJun Park & Sung-Min Lee \\
Hyunwoo Kim & Taehyeong Kim \\
Jaehyoung Park & Taewhan Kim \\
Jaehyun Kim & Wonseok Lee \\
Jaeseok Kim & Wonyoung Lee \\
Jaeyong Lee & Youngjin Kim \\
Jeongho Kim & Young S. Kwon \\
Jeongyong Shim & Yuna Lee \\
Jihwan Kim & YunJeong Choi \\
Jihyun Ahn & Yunji Lee \\
Jii Cha & Yunmi Heo \\
Jimin An & Yuseon Kim \\
Ji-Na Kim &  \\
\end{tabular}\par}

\medskip
\noindent

\clearpage
\end{document}